\documentclass{article}
\usepackage{microtype}
\usepackage{balance}
\usepackage{graphicx}
\usepackage{booktabs}
\usepackage[hyperfootnotes=false]{hyperref}

\usepackage[preprint]{icml2027}
\renewcommand{\today}{December 30, 2026}
\usepackage{amsmath,amssymb,mathtools,amsthm}
\theoremstyle{plain}
\newtheorem{theorem}{Theorem}[section]
\newtheorem{proposition}[theorem]{Proposition}
\newtheorem{lemma}[theorem]{Lemma}

\theoremstyle{definition}

\theoremstyle{remark}

\newcommand{\EE}{\mathbb E}

\newcommand{\risk}{\mathcal R}
\newcommand{\ip}[2]{\langle #1,#2\rangle}
\newcommand{\bnorm}[1]{\lVert #1\rVert}
\hypersetup{pdfsubject={Convex optimization and randomized gradient descent},colorlinks=true,citecolor=blue!55!black,linkcolor=blue!55!black,urlcolor=blue!55!black}
\icmltitlerunning{Canopy Gradient Descent}
\begin{document}
\lefthyphenmin=2\relax
\righthyphenmin=3\relax
\twocolumn[
\icmltitle{Canopy Gradient Descent Achieves a \texorpdfstring{$T^{-27/20}$}{T\string^(-27/20)} Rate\texorpdfstring{\\}{ }
with Randomized Step Lengths}
\begin{icmlauthorlist}
\icmlauthor{Biswa Sengupta}{ind}
\end{icmlauthorlist}
\icmlaffiliation{ind}{Independent Researcher}
\icmlcorrespondingauthor{Biswa Sengupta}{\href{mailto:biswasengupta@gmail.com}{biswasengupta@gmail.com}}
\icmlkeywords{Canopy, convex optimization, gradient descent, randomized stepsizes, formal verification}
\vskip 0.3in
]
\printAffiliationsAndNotice{}
\hypersetup{pdftitle={Canopy Gradient Descent Achieves a T\string^(-27/20) Rate with Randomized Step Lengths},pdfauthor={Biswa Sengupta}}
\begin{abstract}
For smooth convex minimization, we prove that gradient descent without momentum achieves a worst-case expected last-iterate error of order $T^{-27/20}$. Canopy samples correlated step lengths before optimization and uses exactly $T$ gradient calls on every draw. A tree bounds work on each path while a potential inequality couples paths in expectation. All paths share a step sum $S_T$. A Huber function matches the upper bound $1/(4S_T+2)$ on normalized risk, giving an exact choice among three laws for every $T\ge15$. Lean verifies the existence of these laws, their guarantees and the selection rule. A separate construction reaches exponent $1.3555$ with a larger leading constant. On two logistic regression benchmarks, Canopy improves on the tested scalar schedules, while FISTA with momentum gives the smallest mean training gaps.
\end{abstract}
\section{Introduction}

For gradient descent on smooth convex objectives, the sharp worst-case exponent with a deterministic schedule fixed in advance is $\log_2(1+\sqrt2)\simeq1.2716$, attained by the Silver schedule \citep{silver,ye2026,jeong2026}. Accelerated first-order methods with momentum attain the optimal exponent two \citep{ogm,minimax}. How far can randomization close this gap when the update retains no past gradients or iterates?

Consider a differentiable convex function $f$ on a real Hilbert space with an $L$-Lipschitz gradient, known $L>0$ and minimizer $x_\star$. Given a budget $T$, draw $(h_0,\ldots,h_{T-1})\sim P$ independently of the objective and return $x_T$ after
\begin{equation}
 x_{t+1}=x_t-\frac{h_t}{L}\nabla f(x_t),\qquad h_t\ge0 .
 \label{eq:update}
\end{equation}
The steps may be correlated. The update requires only the current iterate, gradient and step length, making it suitable for memory-constrained devices and stateless workers. The sampler can maintain its state separately.

The worst-case objective for a deterministic schedule can depend on all its steps. A randomized schedule faces a single objective across all draws. This distinction is captured by the normalized risk
\[
 \risk(P)=\sup_{f,x_0,x_\star}
 \frac{\EE_P[f(x_T)-f(x_\star)]}{L\|x_0-x_\star\|^2},
\]
where the supremum is over the class above with $x_0\ne x_\star$.

Canopy bounds the work on every path of a tree and proves progress in expectation across paths. The common step sum gives a lower bound. The key is a matching upper certificate that survives recursive composition and rounding.

\begin{theorem}[Canopy]\label{thm:rate}
For every integer $T\ge15$, Algorithm~\ref{alg:canopy} selects a law $P_T$ from three distributions $P_{j,T}$ using only $T$. Every draw consists of $T$ nonnegative steps, including zero padding, with common sum $S_T$. Then
\begin{align}
 \risk(P_T)&=\min_{0\le j\le2}\risk(P_{j,T})=\frac{1}{4S_T+2}\nonumber\\
 &\le \frac{1250}{3711(T+1)^{27/20}}.\label{eq:bound}
\end{align}
A single scalar Huber function attains this risk on every draw. With ties resolved in favor of the smaller index, the minimizing index is $0$ for $T<2{,}427$, $1$ for $2{,}427\le T<4{,}897$ and $2$ thereafter.
\end{theorem}

\begin{figure*}[t]
\centering
\includegraphics[width=.995\textwidth]{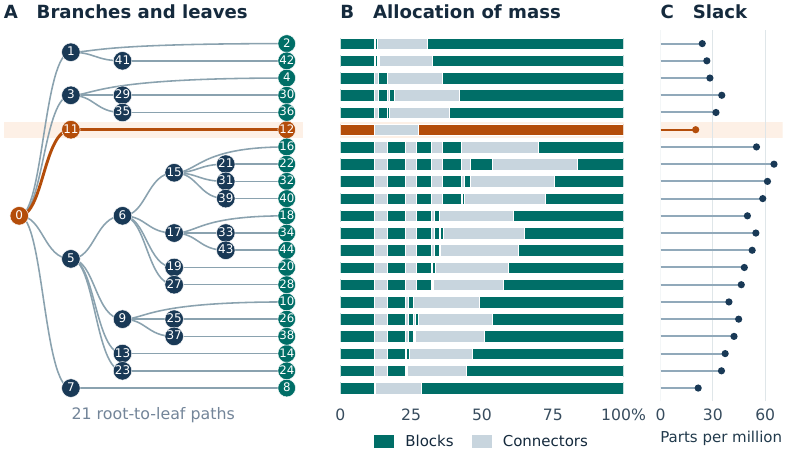}
\caption{Path structure of the $45$-node tree. Each row on the right represents one root-to-leaf path. Block and connector masses sum to one on each path. Slack is one minus the upward-rounded path cost in~\eqref{eq:work}, in parts per million. The three-node path ending at leaf $12$ determines the work bound.}
\label{fig:tree}
\end{figure*}

\paragraph{Strong convexity.}
For a $\mu$-strongly convex objective with $\kappa=L/\mu$, the inequality $\|x-x_\star\|^2\le2(f(x)-f(x_\star))/\mu$ implies that independent restarts every $m=\max\{15,\lceil(5000\kappa/3711)^{20/27}\rceil\}$ calls halve the conditional expected gap. The resulting complexity for relative error $\varepsilon$ in expectation is $O(\kappa^{20/27}\log(1/\varepsilon))$.

\paragraph{Related work.}
\citet[Section~5.2]{divil2026} uses a common terminal weight $1+2\sum_t h_t$ before rejection sampling and obtains exponent $51/40$ for a fixed sampling law. \citet{gsw2026} (GSW) give an explicit ternary schedule with exponent $\log_3(118/29)$ and report constructions reaching at least $1.32$. We compare with their explicit schedule. \citet[Theorems~3.3--4.2]{zhang2026} couples paths through shared prefixes and controls expected work. A five-block tree with identical multisets of child masses achieves $1.28$ without rejection. Conditioning on length gives $1.29$ and $1.30$ for four and eight blocks.

Canopy bounds work on every path despite different multisets of child masses. Retaining the full weight at rounded joins makes the Huber bound tight, extending deterministic analyses \citep{gsw2024,zhangjiang}. This selects among laws with exponents $4/3$, $67/50$ and $27/20$. A separate law reaches $1.3555$ (Section~\ref{sec:verify}). Appendix~\ref{app:chain} rules out exponents above two.
\section{Randomized schedules with a fixed budget}\label{sec:method}

\subsection{A lower bound from the step sum}

The sum of the normalized steps limits the attainable error on objectives with a long interval of constant gradient. For $\delta>0$ consider the Huber function
\begin{equation}
 H_\delta(x)=
 \begin{cases}
 x^2/2 & |x|\le\delta,\\
 \delta(|x|-\delta/2) & |x|>\delta.
 \end{cases}
 \label{eq:huber}
\end{equation}
Its derivative clips $x$ to $[-\delta,\delta]$ and is $1$-Lipschitz. The minimizer is zero.

\begin{lemma}[A common hard instance]\label{lem:huber}
If every schedule under $P$ has nonnegative steps with $\sum_t h_t\le S$, then $\risk(P)\ge 1/(4S+2)$.
\end{lemma}
\begin{proof}
Take $x_0=1$, $L=1$ and $\delta=(2S+1)^{-1}$. For a prefix with step sum $s$, induction gives $x=1-\delta s\ge(1+\delta)/2\ge\delta$. The gradient therefore stays equal to $\delta$. Every draw ends with gap at least $\delta/2$, with equality if its total step length is $S$.
\end{proof}

Consequently an $O(T^{-p})$ rate with a common step sum requires $S=\Omega(T^p)$ \citep{divil2026}. For $p>1$, some steps must grow with $T$. This creates a stability constraint. On $f_\lambda(x)=\lambda x^2/2$ with $L=1$, any step satisfying $\lambda h>2$ increases the magnitude of the iterate.

\subsection{Pathwise control of mass and length}

A block of $e$ steps has \emph{mass} $M=1+\sum_{t<e}h_t$ and occupies $e+1$ slots, one per iterate including the endpoint. A single connector step between two blocks makes their slot counts additive. The final slot requires no gradient query.

A tree represents a distribution over blocks of mass $M$. A leaf draw selects a path $q$. Each node $i$ on $q$ contributes a block of mass $w_iM$, preceded at each nonroot node by a connector $1+a_iM$. With $a_0=0$, the two constraints for a target exponent $p$ are
\begin{align}
 \sum_{i\in q}(w_i+a_i)&=1\quad\text{for every }q,\label{eq:mass}\\
 C_p:=\max_q\sum_{i\in q}w_i^{1/p}&\le1.\label{eq:work}
\end{align}
Equation~\eqref{eq:mass} fixes the step sum at $M-1$. If a child of mass $m$ occupies at most $Km^{1/p}$ slots, the total cost of any path is at most $KM^{1/p}C_p$. Thus~\eqref{eq:work} preserves the same bound under recursion, independently of the leaf probabilities.

For example, path $(0,11,12)$ in Figure~\ref{fig:tree} has probability $1.52\%$. Its blocks account for $84.52\%$ of the mass and its connectors for $15.48\%$. This path attains the largest cost, with $C_{27/20}\le0.999979895$.

\subsection{The Canopy algorithm}

Algorithm~\ref{alg:canopy} first selects a law $j$ and constructs the schedule from a budget of $E=T+1$ slots. The threshold $H_j$ determines when tree $j$ applies. The constants $c_j,b_j$ specify the prefix mass and the target weight for the final objective gap.
\begin{center}
\small
\begin{tabular*}{\columnwidth}{@{\extracolsep{\fill}}ccrrrr@{}}
\toprule
$j$ & $p_j$ & Nodes & $H_j$ & $c_j$ & $b_j$\\
\midrule
0 & $4/3$ & 17 & $3{,}250$ & 0.514 & 1.70\\
1 & $67/50$ & 25 & $12{,}800$ & 0.48888 & 1.616\\
2 & $27/20$ & 45 & $23{,}800$ & 0.45105 & 1.4844\\
\bottomrule
\end{tabular*}
\end{center}
All three laws share two tables for small budgets. The ordinary capacity $A_n$ guarantees that any mass in $[1,A_n]$ fits in $n$ slots. The terminal weight $B_n$ bounds the final error for $n$ slots, with $j_n$ slots allocated to the suffix. Appendix~\ref{app:capacity} specifies the $524$ capacities and Appendix~\ref{app:terminal} the $63$ terminal weights.

\begin{algorithm}[t]
\caption{Canopy gradient descent}\label{alg:canopy}
\begin{algorithmic}[1]
\REQUIRE $T\ge15$, $x_0$, smoothness bound $L$
\STATE $j\gets 0$
\IF{$T \geq 4897$}
 \STATE $j\gets 2$
\ELSIF{$T \geq 2427$}
 \STATE $j\gets 1$
\ENDIF
\STATE $x\gets x_0$, $E\gets T+1$. Start an empty list.
\WHILE{$E \geq 2$}
 \IF{$E\ge64$}
  \STATE $z\gets\lceil10^4 E^{p_j}\rceil/10^4$
  \STATE $(M,W,E)\gets(c_jz,b_jz,E/4)$
 \ELSE
  \STATE $n\gets\lfloor E\rfloor$, $k\gets j_n$
  \STATE $(M,W,E)\gets(A_{n-k},B_n,k)$
 \ENDIF
 \STATE Append \textsc{Block}$_j(M)$, then $1+M(1-2M/W)$
\ENDWHILE
\STATE Pad the list with zeros to length $T$
\FOR{each step $h$ in order}
 \STATE $x\gets x-(h/L)\nabla f(x)$
\ENDFOR
\STATE \textbf{return} $x$
\end{algorithmic}
\end{algorithm}

\textsc{Block}$_j(M)$ returns the empty list for $M=1$ and the single step $M-1$ for $1<M\le1+\sqrt{2}$. The recursion for larger masses has two cases.
\begin{itemize}
\item For $M\le3250$, take the first row with $A_n\ge M$. A zero split calls the $17$-node tree. For split $k>0$, put $P_M(x)=M(M-x)/(M+x)$, $A=\max\{1,P_M(A_{n-k})\}$ and $B=P_M(A)$. Join blocks of masses $A,B$ by $1+AB/M$.
\item For $M>3250$, use the tree of largest index $i\le j$ with $M>H_i$.
\end{itemize}
Each expansion samples an independent leaf and generates only the blocks on its path. Table~\ref{tab:tree} and Appendix~\ref{app:trees} give the tree parameters. The resulting steps can be generated sequentially without evaluating $f$.
\section{Convergence analysis}\label{sec:why}

The proof of Theorem~\ref{thm:rate} has two components. An inequality coupling the endpoints of different paths controls the expected progress of a random block. A separate composition rule converts this inequality into a last-iterate bound that matches Lemma~\ref{lem:huber} at every horizon.

\subsection{Coupling paths on a common objective}

Normalize to $L=1$ by replacing $f$ with $f/L$. For $g_i=\nabla f(x_i)$, $y_i=x_i-g_i$ and $p_i=f(x_i)-\|g_i\|^2/2$, smooth convex interpolation \citep{taylor2017} gives
\begin{equation}
 p_j\ge p_i+\langle g_i,y_j-y_i\rangle .
 \label{eq:support}
\end{equation}
A fixed objective makes~\eqref{eq:support} valid across distinct paths. In the joint law, each node has an independently drawn block shared by all paths through it. An independent leaf draw followed by marginalization over unused nodes recovers Algorithm~\ref{alg:canopy}.

\paragraph{An invariant in expectation.}
For a block of $e$ steps with mass $M$, define the signed quantity \citep{divil2026}
\[
\begin{aligned}
 C={}&\sum_{t<e}h_t\big[2(f_t-f_e)+(1-h_t)\|g_t\|^2\big]\\
    &-M(M-1)\|g_e\|^2 ,
\end{aligned}
\]
where $f_t=f(x_t)$ and $f_\star=f(x_\star)$. A block is \emph{ordinary} if $\EE C\ge0$ for every fixed start $X$ and objective in the class. Individual draws can have negative $C$. Completing the square in~\eqref{app:block} at a minimizer (Appendix~\ref{app:ordinary-extras}) gives
\[
\begin{aligned}
 \|X-x_\star\|^2\ge {}&C+(4M-2)(f_e-f_\star)\\
 &+\|x_e-x_\star-Mg_e\|^2 .
\end{aligned}
\]
Taking expectations and applying Lemma~\ref{lem:huber} with $S=M-1$ gives the exact risk $1/(4M-2)$. Section~\ref{sec:terminal} improves the finite-horizon constant by using a separate terminal block.

Let $q_l$ denote the path to leaf $l$ with probability $\ell_l$, and let $C_i$ be the quantity above for node $i$. The tree certificate establishes the pointwise inequality
\begin{equation}
 \sum_l\ell_l C(q_l)\ge\sum_i\eta_i C_i,
 \qquad \eta_i\ge0 .
 \label{eq:couple}
\end{equation}
Here $\eta_i=\pi_i+\sum_j S_{ij}/w_i$, where $\pi_i$ is the visitation probability and $S$ is a nonnegative matrix of multipliers. Conditioning on the strict ancestors of $i$ fixes its starting point and preserves its sampling law. Thus each ordinary child contributes nonnegative expected credit. Taking expectations in~\eqref{eq:couple} proves the invariant for the parent.

\paragraph{Certificate construction.}
For fixed topology, masses and probabilities, finding multipliers $R,S\ge0$ for~\eqref{eq:support} and the child inequalities is a semidefinite feasibility problem. Linear balance cancels the function values, leaving a quadratic form in the gradients and shifted endpoints. For each candidate topology the search seeks to maximize $p$ subject to~\eqref{eq:mass}--\eqref{eq:work}, nonnegativity, balance and a positive semidefinite residual. A factorization of that residual permits joint optimization of masses, leaf probabilities and multipliers. Adding or removing branches changes the feasible set. The certificate uses rational coefficients satisfying exact balance and integer elimination of the full matrix (Appendix~\ref{app:cert}).

\paragraph{Tree structure and scaling.}
Node $6$ is a leaf in the $17$- and $25$-node trees. In the $45$- and $85$-node trees, the path $0\to5\to6\to15$ has nonroot masses between $5\%$ and $7\%$ of $M$. From $45$ to $85$ nodes the longest path grows from six to seven nodes, and the subtree at $15$ expands from four to eleven leaves.

The four certificates contain $204$, $300$, $936$ and $3{,}883$ ordered pairs of incomparable nodes with $R_{ij}+S_{ij}>0$. Of these cross-branch comparisons, $351$ and $1{,}780$ involve the subtree at $15$ in the two larger trees. These counts describe the fitted certificates without isolating the effect of depth.

At the stated exponents the shallow path $(0,11,12)$ determines $C_p$ in both larger trees. Leaf $12$ carries $72.58\%$ and $74.72\%$ of $M$, leaving only $20.1$ and $15.0$ parts per million of slack. As $p$ rises, deeper paths become limiting. For a fixed tree the equation $C_p=1$ gives the exact work threshold (Appendix~\ref{app:critical}). The two thresholds are approximately $1.350050$ and $1.355540$, well below $7/5$.

\begin{figure}[t]
\centering
\includegraphics[width=.995\columnwidth]{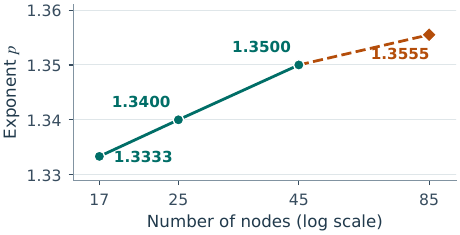}
\caption{Certified exponents for four trees. The slopes $\Delta p/\Delta\log_2 n$ decrease from $0.0120$ to $0.0118$ to $0.0060$. The dashed segment connects the largest terminal tree to the separate construction of Section~\ref{sec:verify}. These four points describe achievable rates and impose no upper limit on other trees.}
\label{fig:scaling}
\end{figure}

\begin{figure*}[t]
\centering
\includegraphics[width=.985\textwidth]{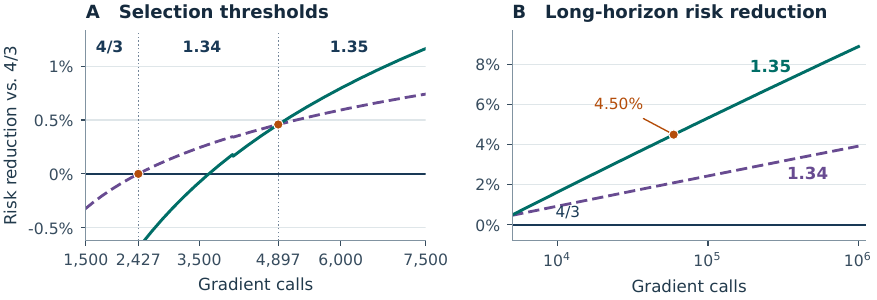}
\caption{Exact risk reductions relative to the $4/3$ law. The upper envelope gives the selected schedule, which changes at $2{,}427$ and $4{,}897$ calls. Its risk reduction reaches $4.50\%$ at $59{,}048$ calls and $8.90\%$ at one million. The curves follow analytically from the terminal weights.}
\label{fig:selector}
\end{figure*}

\subsection{Exact risk at every horizon}\label{sec:terminal}

A terminal block of weight $V$ satisfies the potential inequality~\eqref{app:terminalineq}. In particular, from any start $X$ its expected final gap is at most $\|X-x_\star\|^2/(2V)$. The following identity is essential for sharp finite-horizon comparisons.

\begin{lemma}[Terminal weight]\label{lem:weight}
Let an ordinary prefix of mass $M$ precede an independent terminal suffix of weight $V$. If $W>2M$ and $(W-2M)^2\le VW$, the connector $1+u$ with $u=M(1-2M/W)$ gives a terminal block of weight
\[
 Q=V+2(M+u),\quad Q-W=V-\frac{u^2W}{M^2}\ge0 .
\]
\end{lemma}

Lemma~\ref{app:endjoin} proves this statement by choosing the interpolation point using the actual suffix weight. The prefix and connector add $M+u$ to the step sum. Retaining $Q$ therefore preserves the identity between weight and step sum even when rounding makes the inequality strict.

\begin{proof}[Proof of Theorem~\ref{thm:rate}]
For $M\ge20$, Proposition~\ref{prop:transfer-blocks} bounds the number of slots by $K_jM^{1/p_j}$ with $K_j$ equal to $1.235$, $1.27936$ and $1.35266$, respectively. The proof applies~\eqref{eq:work} recursively above each mass threshold and uses the preceding tree below it.

For $E\ge64$, the prefix of mass $c_jz$ occupies at most $3E/4$ slots. The remaining $E/4$ slots give a suffix of weight at least $b_j(E/4)^{p_j}$, sufficient for Lemma~\ref{lem:weight} with $W=b_jz$ by~\eqref{eq:transfer-constants}. The common terminal table covers $16\le E<64$. Starting from weight one for the empty suffix, induction gives $U_j(E)=1+2S_j(E)$, where $S_j(E)$ is the step sum. Lemma~\ref{lem:huber} then matches the terminal upper bound at $E=T+1$,
\begin{equation}
 \risk(P_{j,T})=\frac{1}{2U_j(E)}\le\frac{1}{2b_j E^{p_j}}.
 \label{eq:each}
\end{equation}
The common small-budget suffix cancels in pairwise differences of $U_j(E)$. Appendix~\ref{app:switch} bounds the remaining rounded geometric sums and establishes the two switching horizons (Figure~\ref{fig:selector}). The minimizing law inherits the $j=2$ bound for all $T\ge15$.
\end{proof}

\begin{figure*}[t]
\centering
\includegraphics[width=.97\textwidth]{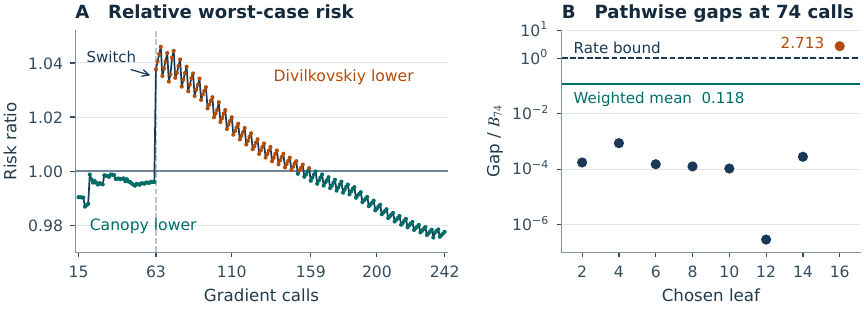}
\caption{Finite-horizon and single-draw effects. \textbf{A.} Canopy's exact risk divided by Divilkovskiy's for each integer budget from 15 to 242. The switch to the asymptotic rule causes a jump at 63. \textbf{B.} At $T=74$ one leaf determines the whole trajectory. On $H_{0.012176}$, leaf $16$ overshoots while the mean stays below the four-thirds bound $B_{74}=5/(17\cdot75^{4/3})$.}
\label{fig:reversals}
\end{figure*}

\subsection{Comparison with existing schedules}\label{sec:tight}

\begin{table}[t]
\caption{Normalized worst-case expected gaps at \mbox{$T = 59{,}048$} calls, in units of $10^{-7}$. The Huber lower bounds and the power-law upper bounds are rounded outwards. The exact risks in the middle column are rounded to nearest.}
\label{tab:risk}
\centering\small
\setlength{\tabcolsep}{3pt}
\begin{tabular*}{\columnwidth}{@{\extracolsep{\fill}}lrrr@{}}
\toprule
Schedule & Lower & Risk & Rate bound\\
\midrule
OBS-F & 1.81267 & 1.81268 & 1.81417\\
Divilkovskiy & 1.83234 & 1.83235 & 1.83443\\
GSW, ternary & 2.00955 & 2.00956 & 4.01912\\
Zhang, four blocks & 10.46487 & 10.46488 & 41.85942\\
Zhang, five blocks & 4.74358 & 4.74359 & 9.48717\\
Zhang, eight blocks & 10.12949 & 10.12952 & 40.51798\\
\midrule
Canopy, $4/3$ & 1.27722 & 1.27722 & 1.27910\\
Canopy, $1.34$ & 1.25046 & 1.25047 & 1.25056\\
\textbf{Canopy, 1.35} & \textbf{1.21975} & \textbf{1.21975} & \textbf{1.21979}\\
\bottomrule
\end{tabular*}
\end{table}

At $T=3^{10}-1=59{,}048$, a native horizon of GSW, Canopy has $S_T=2{,}049{,}592.92576\ldots$. Its rate bound lies below every competing Huber lower bound in Table~\ref{tab:risk}. All draws of the Divilkovskiy and Zhang schedules fit this budget, so conditioning leaves their risks unchanged (Appendix~\ref{app:finite}). Despite its higher exponent of $13/10$, Zhang's eight-block schedule has a larger lower bound than Divilkovskiy or GSW because of the prefactor $(4.2)^{13/10}$ in \citet[Theorem~4.2]{zhang2026}.

The ordering changes at short horizons. Divilkovskiy's Algorithm~2 has lower risk than Canopy at $63$--$150$, $152$--$154$ and $158$ calls. The first reversal occurs when the terminal recursion replaces the table and the weight drops from $454.04$ to $444.37$ (\mbox{Figure~\ref{fig:reversals}A}). Deterministic OBS-F \citep{gsw2024} has lower risk than Canopy at $15$--$154$, $156$--$158$, $161$--$162$ and $166$ calls. For each method, Canopy has lower risk at every other $T\ge15$. It also improves on Silver and ternary GSW at their native horizons and on all three Zhang schedules for $T\ge15$ (Appendix~\ref{app:horizons}).

\subsection{Formal guarantees and asymptotic rates}\label{sec:verify}

Lean derives~\eqref{eq:support} from smoothness and convexity, verifies~\eqref{eq:couple} and the work bounds, and constructs three laws. The Huber example and the exact weight comparisons complete the proof under Lean's standard axioms. This is an existence theorem in exact arithmetic. Appendix~\ref{app:capacity} connects the recursion to the sampler. The software and comparisons with other methods are outside the formalization.

Direct conversion of an ordinary block yields exponents $1373/1017\simeq1.350049$ on $45$ nodes and $2711/2000=1.3555$ on $85$ nodes (Appendix~\ref{app:ordinary-extras}). The latter uses Lean's compiler for one $170\times170$ matrix check. Independent integer elimination confirms the result.

To quantify the crossover, let $p=2711/2000$, $K=1.235\cdot60{,}000^{3/4-1/p}$ and $d_2=c_2(2-2c_2/b_2)$. The $85$-node mass is asymptotic to $(E/K)^p$. Summing~\eqref{eq:switch-sums} gives $S_2(E)\sim d_2 E^{p_2}/(1-4^{-p_2})$, so
\[
 \frac{\risk_{85}}{\risk(P_T)}
 \sim \frac{K^p d_2}{1-4^{-p_2}}E^{-11/2000}.
\]
The prefactor is $1.18636$ to six significant digits. At $59{,}048$ calls, $\risk_{85}\simeq1.36224\times10^{-7}$, above all three Canopy risks. The ratio is $1.00628$ at $10^{13}$ calls and $0.99361$ at $10^{14}$, rounded to five decimal places.
\section{Experiments}\label{sec:bench}

We test tightness, variability across draws and training performance at equal gradient budgets. We count calls at zero steps and use binary64 arithmetic unless stated otherwise.

\begin{figure*}[t]
\centering
\includegraphics[width=.965\textwidth]{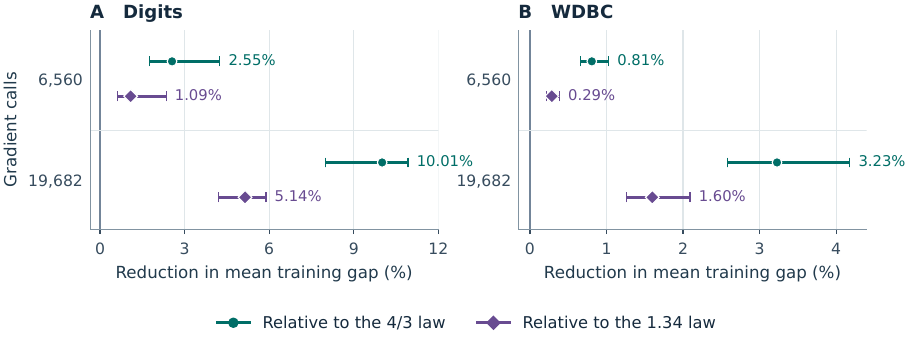}
\caption{Relative reduction in mean training gap from using the selected $45$-node law in place of either smaller law. Each estimate is $100$ times one minus the ratio of mean gaps. Bars are pointwise $95\%$ bootstrap intervals over subsets and schedules. The horizontal scales differ across datasets.}
\label{fig:training}
\end{figure*}

\subsection{Tightness on scalar objectives}

For $x_0=L=1$, the scalar families $\lambda x^2/2$ and $H_\delta(x)$ separate the effects of curvature and total step length. For each family we maximize the mean final gap over $401$ logarithmically spaced parameters in $[10^{-8},1]$. Averaging over schedules before maximizing enforces the order of quantifiers in $\risk$.

We use $4{,}095$, $6{,}560$, $8{,}191$, $19{,}682$ and $59{,}048$ calls. Each Canopy law uses $64$ draws per budget ($32$ at the largest), shared across the grid. At $59{,}048$ we include unit steps, OBS-F, the exact mixture of Divilkovskiy's six outcomes and $32$ draws each of GSW and the three Zhang schedules.

\begin{table}[t]
\caption{Scalar objective gaps at $59{,}048$ calls in units of $10^{-7}$. The first two columns give the maximum mean gap on each grid. The last uses Canopy's worst-case Huber width for every method.}
\label{tab:bench}
\centering\small
\setlength{\tabcolsep}{2pt}
\begin{tabular*}{\columnwidth}{@{\extracolsep{\fill}}lrrr@{}}
\toprule
Schedule & Quadratic & Huber & Fixed width\\
\midrule
Unit & 15.5729 & 42.3248 & 2.4044 \\
Zhang, four blocks & 3.7966 & 10.4648 & 2.2973 \\
Zhang, five blocks & 1.7223 & 4.7434 & 2.1259 \\
Zhang, eight blocks & 3.6685 & 10.1272 & 2.2926 \\
GSW & 0.7299 & 2.0094 & 1.6991 \\
Divilkovskiy & 0.6605 & 1.8322 & 1.6275 \\
OBS-F & 1.8127 & 1.8127 & 1.6187 \\
\midrule
Canopy, $4/3$ & 0.4596 & 1.2769 & 1.2746 \\
Canopy, $1.34$ & 0.4498 & 1.2504 & 1.2497 \\
\textbf{Canopy, 1.35} & \textbf{0.4385} & \textbf{1.2194} & \textbf{1.2198} \\
\bottomrule
\end{tabular*}
\end{table}

The Huber grid recovers Canopy's exact risk to within $0.045\%$ at all five budgets. At $59{,}048$ calls the peak quadratic gap is $4.3854\times10^{-8}$, about $36\%$ of exact risk (Table~\ref{tab:bench}). The pointwise standard error of $7.0\times10^{-12}$ excludes uncertainty from maximizing over the grid. For OBS-F both grids peak at parameter one, where the measured gap matches its risk to the displayed precision.

The last column isolates the step sum. With $\delta=1/(2S_T+1)$, each schedule has sum $S\le S_T$, constant gradient and final gap $\delta[1-(S+1/2)\delta]$. All $32$ Canopy draws agree to relative error below $9\times10^{-13}$. On $x^2/2$ at $T=74$, replacing steps by their coordinate means preserves $S_T$ but raises the gap from $4.52\times10^{-7}$ in expectation to $7.56\times10^{20}$ (Appendix~\ref{app:mechanism}).

\subsection{Single-draw variability and confidence}

Equality on the worst-case Huber instance does not imply uniform performance on other instances. At $T=74$, enumeration of all eight paths on $H_{0.012176}$ gives a mean gap of $0.11805B_{74}$, where $B_{74}=5/(17\cdot75^{4/3})$. One path, ending at leaf $16$ with probability $0.0434$, incurs $2.7134B_{74}$. Every other gap is below $0.000864B_{74}$ (Figure~\ref{fig:reversals}B).

For $x_0\ne x_\star$ let \mbox{$B=\risk(P_T)L\|x_0-x_\star\|^2$}. Markov's inequality gives
\[
 \Pr\!\left(f(x_T)-f(x_\star)\ge B/\delta\right)\le\delta
 \quad(0<\delta<1).
\]
If exact function values are available, choosing the best of $k$ independent runs from the same start yields a gap below $2B$ with probability at least $1-2^{-k}$. This follows by taking $\delta=1/2$ and costs $kT$ gradients and $k$ final value queries.

\subsection{Regularized logistic regression}

We minimize the regularized logistic loss
\[
 F(x)=\frac1n\sum_{i=1}^n\log(1+e^{-y_i a_i^\top x})
            +\frac{\mu}{2}\|x\|^2,\quad \mu=10^{-6},
\]
on Digits (odd versus even) and Wisconsin Diagnostic Breast Cancer (WDBC) \citep{digits,wdbc}. Each dataset yields $12$ random subsets containing $80\%$ of the observations, sampled without replacement within subsets. Standardization within each subset and a regularized intercept give design matrices $A$ of dimensions $1437\times65$ and $455\times31$. All methods start at zero, where the Hessian attains the global bound $L=\|A\|_2^2/(4n)+\mu$. The training gap is $F(x_T)-F(r)$, with a common Newton reference satisfying $\|\nabla F(r)\|^2/(2\mu)<10^{-16}$ numerically. The reference solve is excluded from all budgets.

Both horizons in Table~\ref{tab:tasks} are native to GSW. We share $16$ draws per randomized method and horizon across subsets. The selected law uses the $45$-node tree one to three times at $6{,}560$ calls and four to nine times at $19{,}682$. Pointwise $95\%$ intervals use $10{,}000$ bootstrap replicates with paired resampling of subsets and independent resampling of schedule indices per method. The intervals describe variation conditional on these datasets. Subsets overlap and horizons share problems.

\begin{table*}[t]
\caption{Training gaps by gradient budget. Each entry averages a within-subset statistic over $12$ subsets. P90 and Max denote the $90$th percentile and maximum of $16$ draws. Dashes indicate deterministic methods. The numbers beside Zhang denote block counts. Bold marks the selected law.}
\label{tab:tasks}
\centering\small
\setlength{\tabcolsep}{2pt}
\begin{tabular*}{\textwidth}{@{\extracolsep{\fill}}l*{12}{r}@{}}
\toprule
 &\multicolumn{6}{c}{Digits ($10^{-6}$)}&\multicolumn{6}{c}{WDBC ($10^{-3}$)}\\
\cmidrule(lr){2-7}\cmidrule(l){8-13}
&\multicolumn{3}{c}{6,560 calls}&\multicolumn{3}{c}{19,682 calls}&\multicolumn{3}{c}{6,560 calls}&\multicolumn{3}{c}{19,682 calls}\\
\cmidrule(lr){2-4}\cmidrule(lr){5-7}\cmidrule(lr){8-10}\cmidrule(l){11-13}
Schedule & Mean & P90 & Max & Mean & P90 & Max & Mean & P90 & Max & Mean & P90 & Max\\
\midrule
Unit steps & 15.44 & -- & -- & 4.809 & -- & -- & 23.85 & -- & -- & 16.97 & -- & -- \\
Zhang, 4 & 6.113 & 6.125 & 6.129 & 1.478 & 1.487 & 1.487 & 18.95 & 18.96 & 18.96 & 10.22 & 10.24 & 10.24 \\
Zhang, 5 & 2.917 & 2.922 & 2.922 & 0.4625 & 0.4634 & 0.4634 & 13.80 & 13.81 & 13.81 & 6.413 & 6.415 & 6.415 \\
Zhang, 8 & 5.961 & 6.037 & 6.057 & 1.426 & 1.436 & 1.437 & 18.84 & 18.88 & 18.88 & 10.09 & 10.11 & 10.11 \\
Zhang, 8 + unit & 4.940 & 4.977 & 4.985 & 1.159 & 1.167 & 1.168 & 17.42 & 17.44 & 17.45 & 9.220 & 9.239 & 9.241 \\
GSW & 1.054 & 1.058 & 1.059 & 0.07983 & 0.08040 & 0.08048 & 8.873 & 8.879 & 8.879 & 3.398 & 3.401 & 3.401 \\
OBS-F & 0.8679 & -- & -- & 0.05699 & -- & -- & 8.227 & -- & -- & 3.054 & -- & -- \\
Divilkovskiy & 0.8733 & -- & -- & 0.05677 & -- & -- & 8.243 & -- & -- & 3.054 & -- & -- \\
\midrule
Canopy, $4/3$ & 0.6194 & 0.6238 & 0.6245 & 0.02468 & 0.02505 & 0.02508 & 7.224 & 7.236 & 7.237 & 2.299 & 2.309 & 2.310 \\
Canopy, $1.34$ & 0.6102 & 0.6132 & 0.6146 & 0.02342 & 0.02361 & 0.02382 & 7.186 & 7.192 & 7.194 & 2.261 & 2.266 & 2.271 \\
\textbf{Canopy, 1.35} & \textbf{0.6035} & \textbf{0.6086} & \textbf{0.6102} & \textbf{0.02221} & \textbf{0.02254} & \textbf{0.02258} & \textbf{7.165} & \textbf{7.175} & \textbf{7.180} & \textbf{2.225} & \textbf{2.231} & \textbf{2.232} \\
\midrule
FISTA & $6.23\!\times\!10^{-4}$ & -- & -- & $2.21\!\times\!10^{-5}$ & -- & -- & 0.03037 & -- & -- & 0.001153 & -- & -- \\
\bottomrule
\end{tabular*}
\end{table*}

\paragraph{Effect of the schedule.}
Relative to the $4/3$ law, the $45$-node law reduces mean gaps by $2.55\%$ and $10.01\%$ on Digits and $0.81\%$ and $3.23\%$ on WDBC as the budget grows (Figure~\ref{fig:training}). The exact risk reductions are $0.94\%$ and $2.74\%$. Both the ordinary trees and terminal parameters change.

Holding the terminal masses and connectors fixed at $6{,}560$ calls isolates the effect of using larger trees. Restricting all ordinary blocks to the $17$-node tree preserves exact risk. The larger trees reduce mean gaps by only $0.94\%$ on Digits and $0.23\%$ on WDBC. At $19{,}682$ calls the restricted construction can require $19{,}767$ calls, so it no longer meets the budget (Appendix~\ref{app:mechanism}).

Canopy has a smaller subset mean than each external scalar baseline in all $48$ comparisons. At $19{,}682$ calls the gap ratios to OBS-F are $0.390$ on Digits ($95\%$ interval $[0.371,0.447]$) and $0.728$ on WDBC ($[0.667,0.774]$). One Digits subset contributes $64.4\%$ of Canopy's total gap. Omitting any one subset gives Digits ratios between $0.386$ and $0.415$. The average of the within-subset maxima exceeds Canopy's mean by $1.66\%$ and $0.31\%$ on the two datasets. Sixteen draws give little information about rarer outcomes.

\paragraph{Padding and momentum.}
At $19{,}682$ calls, Canopy averages $18{,}864$ positive steps and Zhang's eight-block schedule $8{,}534$. Filling the latter's trailing zeros with unit steps reduces its mean gap by $18.72\%$ on Digits and $8.61\%$ on WDBC. Canopy still has smaller gaps on every subset.

FISTA \citep{fista} extrapolates using a previous iterate, outside~\eqref{eq:update}. It has the lowest mean gap in all $48$ comparisons. At $19{,}682$ calls its gaps are $2.21\times10^{-11}$ and $1.15\times10^{-6}$, compared with $2.22\times10^{-8}$ and $2.22\times10^{-3}$ for Canopy.

\subsection{Sensitivity to the smoothness bound}\label{sec:sensitivity}

\begin{table}[!b]
\caption{Mean training gap at $8{,}191$ calls as a function of $\widehat L/L$. The units are given in parentheses for each row.}
\label{tab:sensitivity}
\centering\small
\setlength{\tabcolsep}{2.5pt}
\begin{tabular*}{\columnwidth}{@{\extracolsep{\fill}}lrrrr@{}}
\toprule
Method (scale) & $0.5$ & $0.9$ & $1.0$ & $2.0$\\
\midrule
\multicolumn{5}{@{}l}{\emph{Digits}}\\[-1pt]
Canopy ($10^{-7}$) & 0.845 & 2.97 & 3.62 & 10.9 \\
Silver ($10^{-7}$) & 2.29 & 6.52 & 7.66 & 19.1 \\
FISTA ($10^{-10}$) & 0.951 & 2.03 & 1.51 & 5.17 \\
\midrule
\multicolumn{5}{@{}l}{\emph{WDBC}}\\[-1pt]
Canopy ($10^{-3}$) & 3.53 & 5.51 & 5.92 & 9.04 \\
Silver ($10^{-3}$) & 4.97 & 7.31 & 7.78 & 11.4 \\
FISTA ($10^{-5}$) & 0.650 & 1.05 & 1.53 & 3.33 \\
\bottomrule
\end{tabular*}
\end{table}

Let $\rho=\widehat L/L$. Supplying $\widehat L$ scales the normalized steps by $1/\rho$, inducing a law denoted by $P_T/\rho$. For $\rho\ge1$, Lemma~\ref{lem:huber} with step sum $S_T/\rho$ and Theorem~\ref{thm:rate} with smoothness bound $\widehat L$ imply
\[
 \frac{\rho}{4S_T+2\rho}\le\risk(P_T/\rho)
 \le\frac{\rho}{4S_T+2}.
\]
Thus the bound scales by $\rho$, and $\risk(P_T/\rho)/\risk(P_T)\to\rho$ for fixed $\rho\ge1$ as $S_T\to\infty$.

Table~\ref{tab:sensitivity} compares four estimates at a native Silver horizon, $T=2^{13}-1$, using the same $24$ training problems and $16$ Canopy schedules across estimates. Each entry averages over schedules and then subsets. Doubling the bound increases Canopy's mean gap by factors of $3.01$ on Digits and $1.53$ on WDBC. Individual objectives can therefore respond differently from the worst case.

Both underestimates reduce the mean Canopy gap on every subset. The quadratic example in Appendix~\ref{app:unstable} shows the risk of extrapolating this finding. For $f(x)=x^2/2$, $x_0=1$ and $\widehat L=1/2$, each of these $16$ schedules gives $|x_T|\ge2^{12668}$ in exact arithmetic. A positive-probability event under the full law yields $\EE f(x_T)\ge2^{24858}$. Silver and FISTA are also unstable on this quadratic.

\section{Discussion}

Canopy improves on the deterministic Silver exponent by controlling progress in expectation while bounding the cost of every draw. On the two logistic benchmarks, Canopy improves on the tested scalar baselines and trails FISTA. These comparisons measure training error at equal gradient budgets and do not address prediction accuracy or runtime.

The guarantee assumes exact arithmetic. Translating the worst-case Huber instance at $59{,}048$ calls to $x_\star=1024$ and $x_0=1025$ preserves its exact gap. In binary32, $99.43\%$ of positive steps across $32$ draws leave the iterate unchanged, raising the mean gap by $10.89\%$. The relative error in binary64 is $1.01\times10^{-9}$.

The optimal randomized exponent lies between $1.3555$ and two. The fixed-tree work thresholds rule out $7/5$ for these recursions. Whether different trees or a different argument can reach that exponent remains open.

\clearpage
\balance

\clearpage
\appendix
\onecolumn
\section{The block inequality and the base construction}\label{app:proofs}
\begingroup
\newcommand{\apnorm}[1]{\lVert #1\rVert}
\newcommand{\apip}[2]{\langle #1,#2\rangle}
\newcommand{\apE}{\mathbb{E}}
\newcommand{\apL}{\mathcal{L}}
\newcommand{\apQ}{\mathcal{Q}}
\newcommand{\apP}{\mathcal{P}}
The composition inequalities below apply to all four trees. The resulting budget and terminal bounds for $j=0$ extend to the two larger terminal laws in Appendix~\ref{app:transfer}. Appendix~\ref{app:switch} proves the optimality of the selector within this family. All terminating decimals used as parameters denote exact rationals.

\subsection{Interpolation and the block inequality}\label{app:blocks}
Replace $f$ by $f/L$ until the final step. Write $g(x)=\nabla f(x)$,
$G(x)=\apnorm{g(x)}^2$, $y(x)=x-g(x)$ and $p(x)=f(x)-G(x)/2$.
Subscripts on these quantities indicate evaluation at a specified point.
For any $x_i,x_j$,
\begin{equation}\label{app:support}
 p_j\ge p_i+\apip{g_i}{y_j-y_i}.
\end{equation}
This is the smooth convex interpolation inequality \citep{taylor2017}.
Indeed, convexity on the segment from $x$ to $x+v$ gives
$f(x+v)\ge f(x)+\apip{g(x)}{v}$ by taking the right derivative at zero.
The derivative of $f(x+tv)-t\apip{g(x)}{v}-t^2\apnorm{v}^2/2$ is nonpositive
for $0\le t\le1$ by Cauchy--Schwarz and the Lipschitz bound. Thus
$f(x+v)\le f(x)+\apip{g(x)}{v}+\apnorm{v}^2/2$.
Apply the lower estimate from $x_i$ and the upper estimate from $x_j$ at
the common point $x_j-(g_j-g_i)$. Eliminating its function value gives
$f_j\ge f_i+\apip{g_i}{x_j-x_i}+\apnorm{g_j-g_i}^2/2$, equivalent to
\eqref{app:support}.

Call a pair $(v,b)$ admissible if
$b\ge p(x)+\apip{g(x)}{v-y(x)}$ for all $x$.
The set of admissible pairs is convex as an intersection of half-spaces.
It contains $(y_j,p_j)$ for each $j$ and $(x_\star,f(x_\star))$, since the
derivative of $f$ vanishes at a minimizer.

Consider $e$ nonnegative steps $h_0,\ldots,h_{e-1}$ from $X=x_0$.
Their block uses $e+1$ slots, including the endpoint $x_e$. A slot at the
last point is an accounting convention. The analysis can use $g_e$ without
querying it. Define the mass and signed credit as in \citet{divil2026},
\begin{align}
 M&=1+\sum_{t<e}h_t,\qquad
 C=\sum_{t<e}h_t\big[2(f_t-f_e)+(1-h_t)G_t\big]-M(M-1)G_e,\label{app:credit}\\
 C&=\sum_{t<e}\big[2h_t p_t+h_t(2-h_t)G_t\big]
         -2(M-1)p_e-(M^2-1)G_e.\label{app:raw}
\end{align}
The second expression follows by substituting $f_t=p_t+G_t/2$. For every
admissible pair,
\begin{equation}\label{app:block}
 C\le \apnorm{X-v}^2-\apnorm{y_e-v}^2-2M(p_e-b)-M^2G_e.
\end{equation}
To verify this, set $\beta_t=h_t$ for $t<e$, $\beta_e=1$ and use the
auxiliary point $x_{e+1}=y_e$. For each $0\le t\le e$,
\[
 \apnorm{x_t-v}^2-\apnorm{x_{t+1}-v}^2
 =\beta_t(2-\beta_t)G_t-2\beta_t\apip{g_t}{v-y_t}.
\]
After summing, the right side of \eqref{app:block} minus $C$ is precisely
$2\sum_{t=0}^e\beta_t[b-p_t-\apip{g_t}{v-y_t}]\ge0$.

\subsection{Ordinary blocks and two-child composition}\label{app:binary}
An ordinary block of mass $M$ and cost at most $n$ is a finite law on steps
with mass $M$ and at most $n$ slots on each draw, satisfying $\apE C\ge0$
for every normalized objective and every fixed start. Joining two step lists
of masses $A,B$ by one step of length $1+t$ gives mass $A+B+t$. The slot
counts add, since the joining step uses the first list's endpoint.

\paragraph{Base blocks.}
The empty list has mass one, one slot and zero credit. For $1<M\le1+\sqrt2$
use the single step $h=M-1$. With $\Delta=g_0-g_1$, the two interpolation
inequalities give
$2(f_0-f_1)\ge 2h\apip{g_1}{g_0}+\apnorm{\Delta}^2$ and
$h\apip{\Delta}{g_0}\ge\apnorm{\Delta}^2$, the latter by addition. Hence
\[
 C\ge h\big[G_0-G_1+(1-h)\apnorm{\Delta}^2\big]
 =2h\apip{\Delta}{g_0}-h^2\apnorm{\Delta}^2
 \ge(2-h^2)\apnorm{\Delta}^2\ge0 .
\]

\begin{lemma}[Binary composition]\label{app:bin}
Let $A,B\ge1$, $M=A+B+t$ and $t=AB/M\ge0$.
Two independent ordinary blocks of masses $A,B$ joined by $1+t$ give
an ordinary block of mass $M$.
\end{lemma}
\begin{proof}
Denote the endpoint data of the two blocks by $(y_i,p_i,g_i)$, $i=0,1$,
and their credits by $C_0,C_1$. The second starts at $y_0-tg_0$.
Subtracting the child expressions in \eqref{app:raw} from the combined
expression gives
\begin{equation}\label{app:binaryexp}
 C-C_0-C_1=2(M-B)(p_0-p_1)+(A^2-t^2)G_0-(M^2-B^2)G_1.
\end{equation}
Put $d=y_1-y_0$. Testing \eqref{app:block} for the second block at
$(y_0,p_0)$ and $(y_1,p_1)$, respectively, gives
\[
 C_1\le t^2G_0-\apnorm{d}^2+2B(p_0-p_1)-B^2G_1,
 \qquad C_1\le\apnorm{d+tg_0}^2-B^2G_1 .
\]
Add the two inequalities and use $\apip{g_0}{d}\le p_1-p_0$ to obtain
$C_1\le t^2G_0+(B-t)(p_0-p_1)-B^2G_1$.
The mass identities imply
$(M^2-B^2)t^2=B^2(A^2-t^2)$ and
$(M^2-B^2)(B-t)=2B^2(M-B)$.
Multiplying the bound for $C_1$ by $(M^2-B^2)/B^2\ge0$ and applying
\eqref{app:binaryexp} yields $C\ge C_0+(M/B)^2 C_1$.
Conditional on the first draw, the second start is fixed and the second
law is unchanged. Thus $\apE C_1\ge0$, and the result follows.
\end{proof}

\subsection{Composition on a tree}\label{app:tree}

\begin{table}[ht]
\centering
\caption{The $17$-node base tree. Entries $\widehat{w}_i,\hat{a}_i,\widehat{\pi}_i$ are $10^4$ times the mass fraction, connector fraction and visit probability. For a leaf, the last entry gives its sampling probability on the same scale.}
\label{tab:tree}
\small
\renewcommand{\arraystretch}{1.12}
\begin{tabular}{@{}rrrrr@{\qquad\qquad}rrrrr@{}}
\toprule
$i$ & $\rho(i)$ & $\widehat{w}_i$ & $\hat{a}_i$ & $\widehat{\pi}_i$ &
$i$ & $\rho(i)$ & $\widehat{w}_i$ & $\hat{a}_i$ & $\widehat{\pi}_i$\\
\midrule
0 & -- & 1548 & 0 & 10000 & 9 & 0 & 62 & 15 & 1215 \\
1 & 0 & 185 & 71 & 1566 & 10 & 9 & 6586 & 1789 & 1215 \\
2 & 1 & 6251 & 1945 & 1566 & 11 & 5 & 342 & 130 & 1190 \\
3 & 0 & 561 & 221 & 2059 & 12 & 11 & 3994 & 2490 & 1190 \\
4 & 3 & 5491 & 2179 & 2059 & 13 & 5 & 111 & 28 & 1205 \\
5 & 0 & 951 & 545 & 5160 & 14 & 13 & 4481 & 2336 & 1205 \\
6 & 5 & 4858 & 2098 & 981 & 15 & 7 & 511 & 109 & 434 \\
7 & 5 & 992 & 413 & 1784 & 16 & 15 & 1987 & 2944 & 434 \\
8 & 7 & 2998 & 2553 & 1350 &  & & & &  \\
\bottomrule
\end{tabular}
\end{table}
Index the $n$ nodes of a tree by $0,\ldots,n-1$, with root $0$, parent
$\rho(i)$, children $J_i$ and leaf set $\apL$. Table~\ref{tab:tree} gives the base example.
Let $q_l$ be the path from the root to $l\in\apL$ and
$\apP=\{q_l:l\in\apL\}$. Write $\ell_i$ for the leaf probability, extended
by zero to internal nodes, and
$\pi_i=\sum_{l:i\in q_l}\ell_l$ for the probability of visiting $i$.
The relative masses $w_i$ and incoming gaps $a_i$ have $a_0=0$ and
$\sum_{i\in q}(w_i+a_i)=1$ on each path.

\begin{lemma}[Tree composition]\label{app:treelemma}
Suppose the tree passes the balance and matrix checks of Appendix~\ref{app:cert} and each node $i$ has an ordinary block of mass $w_i M$ and cost
at most $k_i$. Draw a leaf according to $\ell$ and execute the blocks
along its path in order, with independent draws and one step $1+Ma_i$
immediately before each nonroot block. This is an ordinary block of mass
$M$ and cost at most $\max_{q\in\apP}\sum_{i\in q}k_i$.
\end{lemma}
\begin{proof}
The mass identity follows by summing the node masses and connector
increments $Ma_i$ along the path. Slot counts add under each join. For the credit calculation
we use a shared-prefix coupling as in \citet{zhang2026,gsw2026}. Draw all
$n$ child schedules independently, use the same schedule whenever a node
is shared, then draw the leaf independently. For each fixed leaf the
unused schedules integrate to one. This gives precisely the distribution
obtained by sampling only the visited nodes. Evaluate every path on the
same fixed objective for purposes of the proof.

\paragraph{Endpoint expansion.}
Let $Y_i$ be the start of child $i$, $z_i$ its shifted endpoint, $g_i$
the endpoint gradient, $G_i=\apnorm{g_i}^2$, $v_i=p_i/M$ and $c_i=C_i/M^2$.
In particular $Y_0=X$ and $Y_j=z_i-Ma_jg_i$ when $j\in J_i$.
For the total credit $C(q_l)$ of a single path, \eqref{app:raw} gives
\begin{align}
 \frac{C(q_l)}{M^2}-\sum_{i\in q_l}c_i
 &=\sum_{i\in q_l}\big(2w_i v_i+w_i^2G_i\big)
 +\sum_{j\in q_l\setminus\{0\}}
    \big(2a_j v_{\rho(j)}-a_j^2G_{\rho(j)}\big)
 -2v_l-G_l.\label{app:pathexp}
\end{align}
Indeed, each internal endpoint contributes the canceled endpoint
deduction $2(Mw_i-1)p_i+((Mw_i)^2-1)G_i$ and the connector
$2(1+Ma_j)p_i+(1-M^2a_j^2)G_i$. At the leaf the combined endpoint
deduction replaces the connector. Define
\[
 \alpha_i=\pi_iw_i+\sum_{j\in J_i}\pi_j a_j-\ell_i,\qquad
 \beta_i=\pi_iw_i^2-\sum_{j\in J_i}\pi_j a_j^2-\ell_i .
\]
Averaging \eqref{app:pathexp} over the leaf alone yields the identity
\begin{equation}\label{app:leafexp}
 \sum_{l\in\apL}\ell_l\frac{C(q_l)}{M^2}-\sum_i\pi_i c_i
 =2\sum_i\alpha_i v_i+\sum_i\beta_i G_i=:F .
\end{equation}

\paragraph{Cross-branch comparisons.}
Applying \eqref{app:support} at two endpoints and \eqref{app:block} to
child $i$ with admissible pair $(z_j,Mv_j)$ gives
\begin{align}
 U_{ij}&=v_j-v_i-M^{-1}\apip{g_i}{z_j-z_i}\ge0,\label{app:u}\\
 V_{ij}&=M^{-2}\big(\apnorm{Y_i-z_j}^2-\apnorm{z_i-z_j}^2\big)
       +2w_i(v_j-v_i)-w_i^2G_i\ge c_i \qquad (i>0).\label{app:v}
\end{align}
These hold even for endpoints from different paths. Let $R,S$ be the
nonnegative rational matrices specified in Section~\ref{app:cert},
with $S_{0j}=0$, and put $s_i=\sum_j S_{ij}$. Their certificate asserts
\begin{equation}\label{app:residual}
 \apQ=F-2\sum_{i,j}R_{ij}U_{ij}
        -\sum_{i>0,j}(S_{ij}/w_i)V_{ij}\ge0 .
\end{equation}
We verify this finite assertion below. Combining
\eqref{app:leafexp}--\eqref{app:residual} gives, for each realization
of all child schedules,
\[
 \sum_{l\in\apL}\ell_l\frac{C(q_l)}{M^2}
 \ge\sum_i (\pi_i+s_i/w_i)c_i .
\]
Each coefficient on the right is fixed and nonnegative. Node $i$ starts
at a point determined by its strict ancestors. Conditioning on those
ancestors fixes $Y_i$ while leaving the law at $i$ unchanged, so the
conditional expectation of $c_i$ is nonnegative. Taking expectations
proves the credit claim.
\end{proof}

\subsection{Exact verification of the tree certificates}\label{app:cert}
The matrix inequality controls expected credit independently of $p$. The exponent appears only in the work bound. For the $45$-node tree the matrix has order $90$.

\paragraph{Scalar balance.}
With $D$ from Table~\ref{tab:treechecks}, write $(\widehat w_i,\hat a_i,\widehat\pi_i)=D(w_i,a_i,\pi_i)$. Verify $w_i>0$, $a_i\ge0$, $a_0=0$ and $\sum_{i\in q}(\widehat w_i+\hat a_i)=D$ on every path. Sum the positive leaf weights up the tree to recover $\widehat\pi_i$, checking $\widehat\pi_0=D$. The supplied $n\times n$ arrays give the numerators of $R,S$ over a common denominator $H>0$. Verify nonnegativity, $S_{0j}=0$ and
\begin{equation}\label{app:balance}
 \alpha_i=\sum_j(R_{ji}+S_{ji}-R_{ij}-S_{ij})\qquad(0\le i<n).
\end{equation}
This cancels the coefficient of every $v_i$ in~\eqref{app:residual}.

\paragraph{Integer matrix.}
Let $d$ be the least common multiple of the reduced denominators of $D^2R_{ij}$ and $D^2S_{ij}/\widehat w_i$. Set $r_{ij}=dD^2R_{ij}$, $s'_{ij}=dD^2S_{ij}/\widehat w_i$ and $\gamma_i=(M/D)g_i$. Substituting $Y_i=z_{\rho(i)}-\hat a_i\gamma_{\rho(i)}$ for $i>0$ gives
\begin{align}
 dDM^2\apQ
 &= dD^3\sum_i\beta_i\apnorm{\gamma_i}^2
   +2\sum_{i,j}r_{ij}\apip{\gamma_i}{z_j-z_i}\nonumber\\
 &\quad+\sum_{i>0,j}s'_{ij}
 \left(\apnorm{z_i-z_j}^2-\apnorm{Y_i-z_j}^2
                  +\widehat w_i^2\apnorm{\gamma_i}^2\right).\label{app:matrix}
\end{align}
Since $D^3\beta_i\in\mathbb Z$, all coefficients are integers. Take $\xi=(\gamma_0,z_0,\ldots,\gamma_{n-1},z_{n-1})$, with $x^\top\xi=\sum_k x_k\xi_k$. A squared norm uses $x=y$ in the following test.

\begin{small}
\begin{algorithmic}
\STATE Initialize $P\gets 0_{2n\times2n}$.
\STATE For each term $c\apip{x^\top\xi}{y^\top\xi}$ on the right of~\eqref{app:matrix}, add $c(xy^\top+yx^\top)$ to $P$.
\WHILE{$P$ is nonempty}
  \STATE Read $P=\left(\begin{smallmatrix}\lambda&u^\top\\u&A\end{smallmatrix}\right)$ and require $\lambda\ge0$.
  \STATE If $\lambda=0$, require $u=0$, set $P\gets A$ and continue.
  \STATE Set $B\gets\lambda A-uu^\top$ and $\delta\gets\gcd_{k,l}|B_{kl}|$, using $1$ for zero or empty $B$. Set $P\gets B/\delta$.
\ENDWHILE
\end{algorithmic}
\end{small}

The symmetric update gives $\mathcal H_P(\xi)=\sum_{k,l}P_{kl}\apip{\xi_k}{\xi_l}=2dDM^2\apQ$ before elimination. Any positive divisor giving an integer $N=B/\delta$ suffices, since each positive pivot satisfies
\[
 \lambda\mathcal H_P(v,\eta)=\apnorm{\lambda v+\sum_k u_k\eta_k}^2+\delta\mathcal H_N(\eta).
\]
Zero rows and columns contribute nothing. Backward induction gives $\mathcal H_P\ge0$ in every real Hilbert space. Since $2dDM^2>0$, this proves~\eqref{app:residual}.

\paragraph{Work on every draw.}
For $1/p=m/b$ with positive integers $m,b$, check $u_i=\lceil10^9 w_i^{m/b}\rceil$ by testing ${(u_i-1)^bD^m}<10^{9b}\widehat w_i^m\le u_i^bD^m$.
The largest path sum $U$ therefore certifies
\begin{equation}\label{app:work}
 \max_{q\in\apP}\sum_{i\in q} w_i^{1/p}\le 10^{-9} U<1,\qquad
 U=\max_{q\in\apP}\sum_{i\in q}u_i .
\end{equation}

\begin{table}[ht]
\centering
\caption{Exact checks. Pairs count $(i,j)$ with $R_{ij}+S_{ij}>0$. The last column gives a leaf attaining $U$.}
\label{tab:treechecks}
\small
\renewcommand{\arraystretch}{1.1}
\begin{tabular*}{\linewidth}{@{\extracolsep{\fill}}rrrrrrrrr@{}}
\toprule
$n$ & Leaves & $D$ & Pairs & Order & Pivots $(+,0)$ & $p$ & $U$ & Leaf\\
\midrule
17 & 8  & $10^4$ & 288 & 34 & $24,10$ & $4/3$ & 999977604 & 12\\
25 & 12 & $10^6$ & 361 & 50 & $36,14$ & $67/50$ & 999977706 & 10\\
45 & 21 & $10^{31}$ & 1115 & 90 & $67,23$ & $27/20$ & 999979895 & 12\\
\midrule
85 & 41 & $10^{31}$ & 4384 & 170 & $127,43$ & $2711/2000$ & 999985010 & 12\\
\bottomrule
\end{tabular*}
\end{table}

The $45$-node tree also gives $U=999999572$ at leaf $12$ for $p=1373/1017$. Lean's kernel checks the first three trees and this refinement. Only the $85$-node matrix requires compiled evaluation and the additional trust in the compiler.

\subsection{Ordinary capacities and recursion}\label{app:capacity}
For the rest of this appendix use only the $17$-node tree, with $p=4/3$ and $K=1.235$. The table of ordinary capacities $A_n$ has $524$ entries, each a multiple of $10^{-6}$. Its endpoints are $A_1=1$ and $A_{524}=3261.745985$.
For $2\le n\le524$ the entries satisfy $A_n>A_{n-1}$ and
\begin{equation}\label{app:kn}
 A_n\ge20\quad\Longrightarrow\quad
 n^4\le K^4\max(A_{n-1},20)^3 .
\end{equation}
The row's split index $j$ determines the construction.
\begin{enumerate}
 \item In 57 rows, $1\le j<n$. With $l=A_j$ and $r=A_{n-j}$ we have
 \begin{equation}\label{app:split}
  A_n^2\le A_n(l+r)+lr .
 \end{equation}
 \item In 466 rows, $j=0$. The assigned slot counts $k_i$ satisfy
 \begin{equation}\label{app:allocate}
  1\le k_i<n,\qquad w_i A_{n-1}\ge1,\qquad
  w_i A_n\le A_{k_i},\qquad
  \max_{q\in\apP}\sum_{i\in q}k_i\le n .
 \end{equation}
\end{enumerate}

\paragraph{Generating the capacity tables.}
Write $\lfloor x\rfloor_\mu=\mu\lfloor x/\mu\rfloor$ for $\mu=10^{-6}$. Both capacity arrays start at one. At length $n=2,\ldots,524$ compute the binary candidate
\begin{equation}
 v=\max_{j}\left\lfloor
  \frac{A_j+A_{n-j}+\sqrt{A_j^2+6A_j A_{n-j}+A_{n-j}^2}}2
  \right\rfloor_\mu,\quad
 \max(1,\lfloor n/2\rfloor-8)\le j\le\lfloor n/2\rfloor .
 \label{app:capgen}
\end{equation}
Ties favor the largest $j$, and the preceding capacity is retained if larger. The resulting capacities for Table~\ref{tab:tree} increase strictly. If $A_{n-1}<162$, choose the binary candidate. Otherwise initialize $c=2v$. Process paths in \emph{increasing numerical leaf order}, $2,4,\ldots,16$. On path $q$ replace $c$ by the maximum of $v$ and the grid points $m\in(v,c)$ satisfying
\[
 \sum_{i\in q} k_i(m)\le n,\qquad
 k_i(m)=\min\big(\{j\in[1,n-1]\cap\mathbb N:A_j\ge w_i m\}\cup\{n\}\big).
\]
The upper endpoint of $(v,c)$ is excluded at every update. The predicate is monotone, so binary search suffices. If the final $c$ exceeds $v$, use $A_n=c$, record a zero split and store $k_i(c)$ at every node. Otherwise use $A_n=v$ and its binary split.

For $n=2,\ldots,63$ let $k_0=\max(1,\lfloor0.26n\rfloor)$. For each integer $1\le k<n$ with $|k-k_0|\le10$, use $a=A_{n-k}$, $b=B_k$ and compute
\[
 \left\lfloor\frac{4a+b+\sqrt{b^2+8ab}}2\right\rfloor_\mu .
\]
The largest candidate is $B_n$, with $j_n$ the largest maximizing $k$. Validity depends only on the inequalities in Appendices~\ref{app:capacity} and~\ref{app:terminal}, independently of the search intervals.

\begin{lemma}\label{app:mass}
For every $1\le n\le524$ and $1\le M\le A_n$ there is an ordinary
block of mass exactly $M$ using at most $n$ slots.
\end{lemma}
\begin{proof}
Induct on $n$. For $M=1$ use the empty list, proving the case $n=1$.
For $n\ge2$ one may reuse the previous row if $M\le A_{n-1}$ and
use the one-step construction if $1<M\le1+\sqrt2$.
Suppose $M>A_{n-1}$ and $M>1+\sqrt2$.
In a tree row \eqref{app:allocate} puts every $w_iM$ in $[1,A_{k_i}]$.
Apply the induction hypothesis at each node and use
Lemma~\ref{app:treelemma}.

In a binary row the quadratic $x^2-x(l+r)-lr$ has one positive root
and one negative root. Thus \eqref{app:split} implies
$M^2\le M(l+r)+lr$. Define
\[
 P_M(x)=\frac{M(M-x)}{M+x},\qquad
 A=\max\{1,P_M(r)\},\qquad B=P_M(A).
\]
On $[0,\infty)$ the map $P_M$ is decreasing and $P_M(1)\ge1$.
The quadratic inequality gives $P_M(r)\le l$, hence $A\le l$.
Since $r\ge1$, we have $1\le A\le P_M(1)<M$.
The identity $P_M(P_M(1))=1$ gives $B\ge1$.
Cross-multiplication shows $B\le r$ exactly when $A\ge P_M(r)$,
which holds by construction. Finally $B=P_M(A)$ implies
$M=A+B+AB/M$. Apply the induction hypothesis at $j$ and $n-j$ and
join by Lemma~\ref{app:bin}. The total cost is at most $n$.
\end{proof}

This induction applies to the sampler in Algorithm~\ref{alg:canopy}. Reusing the preceding row whenever possible gives exactly the first feasible row. The two binary children and all tree children fit their assigned rows, so their first feasible indices are no larger. At a tree, sampling only the visited blocks has the same marginal law as drawing all blocks independently before choosing the leaf. The terminal recursion uses these independent prefixes and pads with zeros, preserving both the endpoint and the step sum.

\begin{proposition}\label{app:ordinary}
For every real $M\ge20$ an ordinary block of mass $M$ exists with
at most $K M^{3/4}$ slots on every draw.
\end{proposition}
\begin{proof}
For $20\le M\le3250$, choose the least $n$ with $A_n\ge M$.
Then $2\le n\le524$ and $A_{n-1}<M$. By \eqref{app:kn},
$n^4\le K^4 M^3$. Apply Lemma~\ref{app:mass}.
For $M>3250$, recursively use the tree with masses $w_iM$.
The extreme proportions in Table~\ref{tab:tree} give
$20<0.0062M\le w_i M\le0.6586M$. The recursion terminates
since after $d$ levels any remaining mass is at most $0.6586^dM$.
Induction from the bottom of this finite recursion gives the cost bound
on every path $q$ by
\[
 \sum_{i\in q} K(w_iM)^{3/4}
 =KM^{3/4}\sum_{i\in q}w_i^{3/4}\le KM^{3/4}
\]
using \eqref{app:work}. The credit property follows at each level
from Lemma~\ref{app:treelemma}.
\end{proof}

\subsection{Terminal composition and the final error}\label{app:terminal}
A terminal block with weight $W>0$ has final value $F$ and a signed
correction $Z$, independent of the choice of admissible pair, such that
\begin{equation}\label{app:terminalineq}
 2W(F-b)\le\apnorm{X-v}^2-Z\quad\text{for every admissible }(v,b),
 \qquad \apE Z\ge0 .
\end{equation}
The expectation is at each fixed start $X$. The correction is used
only in the proof. With no update and one slot, take $W=1$ and $Z=0$.
Indeed admissibility at $X$ gives
$2(f(X)-b)\le\apnorm{X-v}^2-\apnorm{y(X)-v}^2$ by expanding the square.

\begin{lemma}[Exact terminal composition]\label{app:endjoin}
Take an ordinary prefix of mass $M$ and an independent terminal suffix
of weight $V\ge B>0$. Choose a target $W$ satisfying
\begin{equation}\label{app:condition}
 W>2M,\qquad (W-2M)^2\le BW .
\end{equation}
Set $r=1-2M/W$ and $u=Mr$. Joining the two blocks with the step $1+u$
gives terminal weight $Q=V+2(M+u)\ge W$. The slot counts add.
\end{lemma}
\begin{proof}
The connector follows \citet{divil2026}. To retain the surplus when
\eqref{app:condition} is strict, we choose the comparison pair using the
actual suffix weight. Indeed $0<r<1$ and
\[
 Q-W=V-r^2W\ge0,\qquad
 V-r^2Q=(1-r^2)(V-r^2W)\ge0 .
\]
Write $y,p,g,C$ for the prefix endpoint data and credit. Put
$J=Q-M=V+M+2u$, $t=(V+u)/J\in(0,1)$ and $x=y-v$.
The suffix starts at $y-ug$. Apply~\eqref{app:terminalineq} to this
suffix with the admissible pair $t(v,b)+(1-t)(y,p)$ and correction $Z_s$.
Multiplying by $Q/V$ gives
\[
 2Q(F-b)\le (Q/V)\apnorm{tx-ug}^2+2Q(1-t)(p-b)-(Q/V)Z_s .
\]
The difference between the prefix allowance and the first two terms is
\begin{align*}
 &\apnorm{x}^2+M^2\apnorm{g}^2+2M(p-b)
      -(Q/V)\apnorm{tx-ug}^2-2Q(1-t)(p-b)\\
 &=\frac{VM^2-Qu^2}{VJ^2}\apnorm{x-Jg}^2+
   \frac{2(Qu+M^2)}{J}\big(\apip{g}{x}-(p-b)\big)\ \ge0 .
\end{align*}
Expansion proves the identity. The first coefficient is nonnegative since
$V\ge r^2Q$ and the last factor is nonnegative by admissibility.
Using~\eqref{app:block} now gives $2Q(F-b)\le\apnorm{X-v}^2-C-(Q/V)Z_s$.
Conditioning on the prefix fixes the suffix start. Thus $C+(Q/V)Z_s$
has nonnegative mean and is independent of the comparison pair.
The prefix and connector add $(M-1)+(1+u)=M+u$ to the step sum.
Consequently the identity $Q=1+2\sum_t h_t$ passes from the
suffix to the combined block, even for a rounded target $W$.
\end{proof}

\paragraph{Small terminal budgets.}
The terminal weights $B_i$, $1\le i\le63$, are multiples of $10^{-6}$ with $B_1=1$. The suffix index $j=j_i$ in each row $2\le i\le63$ satisfies the following conditions, the second for $i\ge16$.
\begin{align}
 1\le j<i,\qquad B_i>2A_{i-j},\qquad
 (B_i-2A_{i-j})^2&\le B_jB_i,\label{app:terminaltable}\\
 B_i^3&\ge 1.70^3(i+1)^4\qquad (i\ge16).\label{app:terminalfloor}
\end{align}
For each row, apply Lemma~\ref{app:mass} with $i-j$ slots and mass
$A_{i-j}$ and use the inductively constructed suffix of weight at least $B_j$
in $j$ slots. Equation~\eqref{app:terminaltable} allows
Lemma~\ref{app:endjoin} with $W=B_i$, proving by induction that weight at least $B_i$
is attainable in at most $i$ slots. If $16\le E<64$ is real, take
$i=\lfloor E\rfloor$. Then $i\le E<i+1$, so
\eqref{app:terminalfloor} yields $B_i\ge1.70E^{4/3}$ without rounding
the slot count upward.

\paragraph{Large terminal budgets.}
For $E\ge64$ give the suffix a real budget $E/4$. This recursion
reaches $[16,64)$ in finitely many divisions. Assume inductively that
the suffix has weight $B\ge1.70(E/4)^{4/3}$. Write $r=E^{4/3}$ and set
\begin{equation}\label{app:round}
 z=\frac{\lceil10^4r\rceil}{10^4},\qquad M=0.514 z,\qquad W=1.70z .
\end{equation}
The only upward rounding is in the mass scale. Since $r\ge256$,
$r\le z\le r+10^{-4}\le1.000001r$. Thus
$20\le M\le0.5141r$. By Proposition~\ref{app:ordinary} the prefix fits
within $3E/4$ slots since
\[
 (KM^{3/4})^4=K^4M^3\le K^4\,0.5141^3 E^4\le(3E/4)^4 .
\]
For the connector, $W-2M=0.672 z>0$. The two rational inequalities
$16\cdot0.3968^3\le1$ and
$0.672^2\cdot1.000001\le1.70^2\cdot0.3968^2$ give
\[
 (W-2M)^2
 \le0.672^2\cdot1.000001\,rz
 \le1.70^2\,4^{-4/3}rz\le BW .
\]
Lemma~\ref{app:endjoin} now yields a weight $Q\ge W\ge1.70E^{4/3}$ with
at most $3E/4+E/4=E$ slots. This completes the induction.

\paragraph{Equality and the rate.}
Set $E=T+1$. The recursion is finite and every draw uses at most $T$ nonnegative steps. Padding with zeros leaves the sum and endpoint unchanged. The empty suffix has weight one. Induction using Lemma~\ref{app:endjoin} therefore gives the same weight $U(E)=U_0(E)=1+2S_0(E)$ on every path. Apply~\eqref{app:terminalineq} at $(x_\star,f(x_\star))$, take expectations and restore $L$. We obtain
\[
 \apE[F-f(x_\star)]\le
 \frac{L\apnorm{x_0-x_\star}^2}{2U(E)}
 \le\frac{5L\apnorm{x_0-x_\star}^2}{17(T+1)^{4/3}} .
\]
Lemma~\ref{lem:huber} with $S=S_0(E)$ attains the first inequality, proving~\eqref{eq:each} for $j=0$.

\paragraph{Uniform tightness of the power law.}
For $i=1,\ldots,63$ define $D_i=B_i+i\,10^{-6}$. The exact weights of integer rows obey $U_1=1$ and
$U_i=U_{j_i}+4A_{i-j_i}(1-A_{i-j_i}/B_i)$ for $i\ge2$.
Substitution gives $D_{j_i}+4A_{i-j_i}(1-A_{i-j_i}/B_i)\le D_i$ for $i\ge2$, and $D_i^3\le8i^4$ for $16\le i\le63$. Thus $U(E)=U_{\lfloor E\rfloor}\le2E^{4/3}$ for $16\le E<64$.
For larger $E$, put $d=4(0.514)(1-0.514/1.70)=152401/106250$. Then
\begin{equation}\label{app:recur}
 U(E)=U(E/4)+d z(E),\qquad z(E)=10^{-4}\lceil10^4 E^{4/3}\rceil .
\end{equation}
An upper bound $c$ on $U(E/4)/(E/4)^{4/3}$ gives $0.157491c+1.000001d$ as an upper bound on $U(E)/E^{4/3}$ because $4^{-4/3}<0.157491$. This preserves $c=2$. Five applications, rounding upward at each stage, give $1.74935,1.70988,1.70366,1.70268,1.70253$. Since $0.9985\cdot1.70253<1.70$, every integer $E\ge16\cdot4^5$ satisfies $\risk(P_{0,E-1})\ge0.9985\cdot5/(17E^{4/3})$. Summing~\eqref{app:recur} gives $U(E)=d E^{4/3}/(1-4^{-4/3})+O(\log E)$, as each rounding contributes at most $10^{-4}d$. Hence the ratio of exact risk to the four-thirds rate bound tends to $1.70(1-4^{-4/3})/d$.
\endgroup
\section{From ordinary blocks to the three terminal laws}\label{app:transfer}

For $T\ge15$ write $E=T+1$ and $\alpha_j=1/p_j$. Law $j$ uses tree $j$ above mass $H_j$.
All three laws switch to the finite terminal table below $64$ slots.
Every terminating decimal denotes an exact rational.
\begin{center}
\begin{tabular}{@{}ccrrrrrrr@{}}
\toprule
$j$ & $p_j$ & Nodes & $H_j$ & $K_j$ & $c_j$ & $b_j$ &
Range of $w_i$ & $1/(2b_j)$\\
\midrule
$0$ & $4/3$   & 17 & $3{,}250$  & $1.235$   & $0.514$   & $1.70$   & $[0.0062,0.6586]$ & $5/17$\\
$1$ & $67/50$ & 25 & $12{,}800$ & $1.27936$ & $0.48888$ & $1.616$  & $[0.001566,0.698411]$ & $125/404$\\
$2$ & $27/20$ & 45 & $23{,}800$ & $1.35266$ & $0.45105$ & $1.4844$ & $[0.0008405693,0.7258419029]$ & $1250/3711$\\
\bottomrule
\end{tabular}
\end{center}

The credit and work checks in Appendix~\ref{app:cert} play different
roles. Lemma~\ref{app:treelemma} gives nonnegative expected credit
at each composition. The path sums in \eqref{app:work} control the
slot count on every draw. We use $u_i=\lceil10^9 w_i^{\alpha_j}\rceil$
for the tree in row $j$.

\begin{proposition}\label{prop:transfer-blocks}
For each $j=0,1,2$ and $M\ge20$, some ordinary block of mass $M$ uses at most $\lfloor K_j M^{\alpha_j}\rfloor$ slots per draw.
\end{proposition}
\begin{proof}
Proposition~\ref{app:ordinary} gives $j=0$. For $j=1,2$ use the
preceding construction when $M\le H_j$. It fits since
\[
 K_{j-1}M^{\alpha_{j-1}}\le
 K_{j-1}H_j^{\alpha_{j-1}-\alpha_j}M^{\alpha_j}
 \le K_j M^{\alpha_j}.
\]
The two constant checks reduce to $12800\le(K_1/K_0)^{268}$
and $23800^{10}\le(K_2/K_1)^{1809}$.

Above $H_j$ use tree $j$ and recurse at each child mass $w_iM$.
The mass ranges give $20\le w_iM\le M-1$, so induction on
$\lceil M\rceil$ applies.
On every path $q$ the slots, including the connectors, total at most
\[
 \sum_{i\in q}\lfloor K_j(w_i M)^{\alpha_j}\rfloor
 \le K_j M^{\alpha_j}\,10^{-9}\sum_{i\in q}u_i
 \le K_j M^{\alpha_j}.
\]
The slot count is integral. Lemma~\ref{app:treelemma} preserves the mass
and the ordinary credit property. In particular, a block in law $2$
can use all three trees at successive mass scales.
\end{proof}

\paragraph{Terminal weights.}
Set $\varepsilon=10^{-4}$ and $\lambda=1.000001$. Each parameter row satisfies
\begin{equation}\label{eq:transfer-constants}
 b_j64^{p_j-4/3}\le1.70,\qquad
 K_j(c_j\lambda)^{\alpha_j}\le3/4,\qquad
 (b_j-2c_j)^2\lambda\,4^{p_j}\le b_j^2 .
\end{equation}
Each comparison reduces to integers by raising to the denominator
of the fractional exponent and clearing positive denominators.
For $16\le E<64$, the common terminal row $\lfloor E\rfloor$
has weight at least $1.70 E^{4/3}\ge b_j E^{p_j}$ by
\eqref{app:terminalfloor}. For $E\ge64$ use an independent suffix
of budget $E/4$ with inductive weight lower bound $B=b_j(E/4)^{p_j}$.
Set
\[
 z_j(E)=\varepsilon\lceil E^{p_j}/\varepsilon\rceil,\qquad
 M=c_jz_j(E),\qquad W=b_jz_j(E).
\]
Since $E^{p_j}\ge256$, we have $E^{p_j}\le z_j(E)\le
E^{p_j}+\varepsilon\le\lambda E^{p_j}$ and $M\ge20$.
The ordinary prefix costs at most $K_j(c_j\lambda)^{\alpha_j}E\le3E/4$.
Also $b_j>2c_j$ and
\[
 (W-2M)^2\le (b_j-2c_j)^2\lambda E^{p_j}z_j(E)\le BW.
\]
Lemma~\ref{app:endjoin} gives weight at least $W$ in at most $E$ slots.

Write $S_j(E)$ for the step sum of this law. The prefix and its
connector add $M(2-2M/W)$, independently of all draws. Hence the
actual terminal weight is $U_j(E)=1+2S_j(E)$, including any surplus
over $W$. With zero padding to $T$ updates, \eqref{app:terminalineq}
and Lemma~\ref{lem:huber} give
\begin{equation}\label{eq:transfer-risk}
 \risk(P_{j,T})=\frac{1}{2U_j(E)}\le\frac{1}{2b_j E^{p_j}} .
\end{equation}
For each law a single scalar Huber function of width $1/U_j(E)$
attains the equality on every draw.

\section{Exact switching budgets}\label{app:switch}

The selector maximizes $S_j(E)$. To locate its switches, let $n$
be the least nonnegative integer with $E/4^n<64$. The finite
suffix is identical across laws. Expanding the recursion gives
\begin{align}
 S_j(E)&=S_0(E/4^n)+d_j Z_j(E),&
 Z_j(E)&=\sum_{k=0}^{n-1} z_j(E/4^k),\label{eq:switch-sums}\\
 d_j&=c_j(2-2c_j/b_j),&
 (d_0,d_1,d_2)&=\left(\frac{152401}{212500},
 \frac{86097879}{126250000},\frac{62145669}{98960000}\right).\notag
\end{align}
This cancellation lets us compare the rounded sums without computing
the finite suffix or drawing a path.

\paragraph{Geometric bounds.}
Put $\Phi_n(x)=\sum_{k=0}^{n-1}x^k$. The rational intervals below
contain $4^{-p_j}$, as follows by raising the endpoints to powers
$3,50,20$, respectively.
\[
\begin{array}{c|ccc}
 j&0&1&2\\ \hline
 r_j^-&0.1574901&0.1560413&0.153893051\\
 r_j^+&0.1574902&0.1560414&0.153893052
\end{array}
\qquad
 E^{p_j}\Phi_n(r_j^-)\le Z_j(E)
 \le E^{p_j}\Phi_n(r_j^+)+n\varepsilon .
\]
The additive term bounds all upward roundings. If $16\le E<64$,
all three sums coincide. For $64\le E<1024$ they satisfy
$S_0>S_1>S_2$ term by term. Indeed
$1024^{1/150}<1.048$ and $1024^{1/100}<1.072$, while
$1.048\lambda d_1<d_0$ and $1.072\lambda d_2<d_1$.

\paragraph{The intervals containing the switches.}
For $i<j$, let $m=1/(p_j-p_i)$, equal to $150,60,100$ for
$(i,j)=(0,1),(0,2),(1,2)$ respectively. Each row gives a bound
on $E^{1/m}$ for integer $E$ and the resulting order.
\begin{center}
\begin{tabular}{@{}cccl@{\qquad}c@{}}
\toprule
$(i,j)$ & $n$ & Integer $E$ &
Bound on $E^{1/m}$ & Larger sum\\
\midrule
$(0,1)$ & 3 & $[1024,2427]$ & $\le1.0533365$   & $S_0$\\
$(0,1)$ & 3 & $[2428,2762]$ & $\ge1.053339$    & $S_1$\\
$(0,2)$ & 3 & $[1024,3671]$ & $\le1.146602999$ & $S_0$\\
$(0,2)$ & 3 & $[3672,4095]$ & $\ge1.146608203$ & $S_2$\\
$(1,2)$ & 3 & $[1024,4095]$ & $\le1.087$       & $S_1$\\
$(1,2)$ & 4 & $[4096,4897]$ & $\le1.088677635$ & $S_1$\\
$(1,2)$ & 4 & $[4898,16383]$ & $\ge1.088679857$ & $S_2$\\
\bottomrule
\end{tabular}
\end{center}
Raise the tabulated rational $R$ to power $m$ and compare with
the appropriate endpoint. For an upper bound define
$\eta=d_i\Phi_n(r_i^-)-R d_j\Phi_n(r_j^+)$. For a lower bound define
$\eta=R d_j\Phi_n(r_j^-)-d_i\Phi_n(r_i^+)$. In all seven rows, direct
rational substitution gives
\[
 64\cdot4^{n-1}\eta>0.00048>n\varepsilon\max(d_i,d_j).
\]
Since $E^{p_i}\ge E\ge64\cdot4^{n-1}$, the indicated difference
of the two sums is at least $E^{p_i}\eta-n\varepsilon\max(d_i,d_j)>0$.

\paragraph{All larger budgets.}
For $E\ge1024$, three applications of \eqref{app:recur} starting at
$U_0(x)\le2x^{4/3}$ give $U_0(E)\le1.70366 E^{4/3}$.
Since $2763>(1.70366/1.616)^{150}$ and $U_1(E)\ge1.616E^{67/50}$,
law $1$ has strictly smaller risk than law $0$ for $E\ge2763$.

For $i=0,1$ take $k_0=1.18694$ and $k_1=1.1849$. Summing an infinite
geometric upper bound gives $Z_i(E)\le \lambda E^{p_i}/(1-r_i^+)
\le k_i E^{p_i}$. Retaining just the first four terms gives
$Z_2(E)\ge E^{p_2}\Phi_4(r_2^-)$ for $E\ge4096$. Now
\[
 4096^{1/60}>1.1486,\qquad 16384^{1/100}>1.101,\qquad
 d_i k_i < R_i d_2\Phi_4(r_2^-),\quad (R_0,R_1)=(1.1486,1.101).
\]
Thus $S_2>S_0$ for $E\ge4096$ and $S_2>S_1$ for $E\ge16384$.

Since $T=E-1$, law $1$ first improves on law $0$ at $T=2427$.
Law $2$ first improves on laws $0$ and $1$ at $T=3671$ and $4897$,
respectively. Each strict ordering persists. The selector runs law
$0$ for $T<2427$, law $1$ for $2427\le T<4897$ and law $2$ thereafter.
It attains $\min_{0\le j\le2}\risk(P_{j,T})$ with one trajectory.

\section{Two further exponents from ordinary blocks}\label{app:ordinary-extras}

The following variants use an ordinary block directly. They have
different constants and are outside the three-law selector.
\begin{center}
\begin{tabular}{@{}crrrr@{}}
\toprule
$p$ & Nodes & $H$ & Range of $w_i$ & $\max_q\sum_{i\in q}u_i$\\
\midrule
$1373/1017$ & 45 & $23{,}800$ & $[0.0008405693,0.7258419029]$ & $999999572$\\
$2711/2000$ & 85 & $60{,}000$ & $[0.0003386052,0.7472181795]$ & $999985010$\\
\bottomrule
\end{tabular}
\end{center}
For either row put $\alpha=1/p$ and $K=1.235H^{3/4-\alpha}$.
For $20\le M\le H$, Proposition~\ref{app:ordinary} gives cost at most
$1.235 M^{3/4}\le KM^\alpha$. Above $H$
the given ranges imply $20\le w_iM\le M-1$.
Using $u_i=\lceil10^9w_i^\alpha\rceil$, the induction of
Proposition~\ref{prop:transfer-blocks} proves the same bound at
all larger masses.

\paragraph{Direct conversion.}
In the normalization $L=1$ let $x$ be the endpoint of an ordinary
block, $g=\nabla f(x)$, $v=y(x)-x_\star$ and
$\Delta=f(x)-\bnorm{g}^2/2-f(x_\star)$.
Admissibility gives $\Delta\le\ip{g}{v}$. The identity
\begin{align*}
 &\bnorm{v}^2+2M\Delta+M^2\bnorm{g}^2
       -(4M-2)(f(x)-f(x_\star))\\
 &\hspace{12mm}=\bnorm{v-(M-1)g}^2+
       2(M-1)(\ip{g}{v}-\Delta)\ge0
\end{align*}
and \eqref{app:block} give $C+(4M-2)(f(x)-f(x_\star))
\le\bnorm{x_0-x_\star}^2$. Taking expectations uses $\EE C\ge0$.
The common sum $M-1$ and Lemma~\ref{lem:huber} give exact normalized
risk $1/(4M-2)$.

Set $X=(E/K)^p$. Both $M=\max(20,X)$ and
$M=\max(20,\lfloor X\rfloor)$ fit the budget. For $M>20$ this follows
from $KM^\alpha\le E$, and at $M=20$ the original bound
$1.235\cdot20^{3/4}<16$ suffices. For $M\ge20$ we have
$M/(4M-2)\le10/39$ and $(M+1)/(4M-2)\le7/26$.
Since $X\le M$ in the first case and $X<M+1$ in the second,
the two upper bounds are respectively $(10/39)K^p E^{-p}$
and $(7/26)K^p E^{-p}$. For $\alpha=r/s$, the integer-mass choice
is computable by taking an integer root after clearing denominators in
\[
 X^{4r}=\frac{(200E)^{4s}}{247^{4s}H^{3s-4r}} .
\]

\paragraph{Verification scope.}
The $45$-node refinement reuses the matrix of law $2$ and changes
the work exponent. Its proof and the three-law selector use only the
standard Lean axioms. The $85$-node result at $p=1.3555$ additionally
trusts Lean's native compiler for one exact integer check of coefficient
accumulation and positive semidefiniteness of the $170\times170$
matrix. Independent fraction-free elimination over the integers gives
$127$ positive pivots and $43$ zero rows for this matrix.

\paragraph{Failure of the path condition at $p=7/5$.}
At $p=7/5$ the $45$-node path $(0,5,6,15,21,22)$ costs at least $1.064425260$, and the $85$-node path $(0,5,6,15,21,47,48)$ costs at least $1.062389209$. Lean checks these lower bounds by rounding the summands $w_i^{5/7}$ down and comparing integer powers. These inequalities exclude the two fixed sets of weights from~\eqref{eq:work} at $7/5$. They impose no restriction on other trees or certificates.
\section{Step sums at a common budget}\label{app:finite}

Fix $T=59{,}048$. If every draw $u$ has step sum $S(u)$ with $1+2S(u)\le U$, Lemma~\ref{lem:huber} gives the lower bound $1/(2U)$. The rate bounds for Divilkovskiy, ternary GSW and Zhang's eight-block schedule are $2/(9T^{51/40})$, $(29/118)^{10}/2$ and $(4.2/(T+1))^{13/10}$, from \citet[Theorem~2]{divil2026}, \citet{gsw2026} and \citet[Theorem~4.2]{zhang2026}, respectively. The ordering already follows from the outer columns of Table~\ref{tab:risk}.

\paragraph{Canopy.}
A prefix and its terminal connector contribute $M(2-2M/W)$. For $E_r=59{,}049/4^r$ with $0\le r<5$, let $z_{j,r}=10^{-4}\lceil10^4 E_r^{p_j}\rceil$. The remaining indices are $57,22,6,2,1$. Thus every draw under law $j$ has
\[
 S_j(59{,}049)=\sum_{r=0}^4 c_j z_{j,r}(2-2c_j/b_j)
  +\sum_{n\in\{57,22,6,2\}} A_{n-j_n}\left(2-\frac{2A_{n-j_n}}{B_n}\right).
\]
For $j=0,1,2$ respectively the sums, rounded to three decimals, are $1{,}957{,}369.288$, $1{,}999{,}253.305$ and $2{,}049{,}592.926$. Equation~\eqref{eq:transfer-risk} gives the exact risk from the unrounded sums.

\paragraph{Divilkovskiy.}
In Algorithm~2 of \citet{divil2026}, set $r=5/16$, $E_D=(59048-6)/(1.006\cdot1.034)$ and $M_i=((1-r)r^iE_D)^{51/40}$. Since $M_9\ge1>M_{10}$, the last step is $3/2$, giving $W_{10}=4$. For $i=9,\ldots,0$ let
\begin{equation}
 W_i=2M_i+\frac{W_{i+1}+\sqrt{W_{i+1}(W_{i+1}+8M_i)}}2,\qquad
 t_i=\sqrt{W_{i+1}/W_i}.
 \label{eq:refrec}
\end{equation}
Each accepted prefix has sum $M_i-1$, followed by a connector $1+M_i t_i$. Since $2M_i=W_i(1-t_i)$, we get $W_{i+1}+2M_i(1+t_i)=W_i$. Thus $1+2S(u)=W_0$ by induction, including after padding.

For an exact upper estimate start with $b=4$. At each stage take the smallest positive multiple $a$ of $10^{-5}$ with $a^{40}\ge((1-r)r^i E_D)^{51}$, then the smallest multiple $c$ of $10^{-5}$ with $2c-4a-b\ge0$ and $(2c-4a-b)^2\ge b(b+8a)$. Monotonicity in~\eqref{eq:refrec} gives $M_i\le a$ and $W_i\le c$. Replacing $b$ by $c$ at each stage yields $W_0\le2728738.61963<2728739$.

\paragraph{Grimmer, Shu and Wang.}
Write $q=118/29$. The level-zero list is empty. Each level joins three level-$j$ lists with two steps summing to $2+(q-3)q^j$ \citep[Eq.~(1.1)]{gsw2026}. Inductively, $3(q^j-1)+2+(q-3)q^j=q^{j+1}-1$ gives the new sum. At level ten $1+2S(u)=2q^{10}-1\le2488112$.

\paragraph{Zhang.}
For four, five and eight blocks, write $(p,c,h)=(129/100,4,13)$, $(32/25,2,10)$ and $(13/10,4.2,21)$ respectively. The mass $M=(59049/c)^p$ is unchanged by conditioning or padding \citep[Theorems~4.1--4.2]{zhang2026}. The published rate bound is $1/(2M)$ for five blocks and $1/M$ for four and eight. For eight blocks, $(59049/4.2)^{13}\le (493609/2)^{10}$ gives $1+2S(u)\le493608$.

\paragraph{Exact reference risks at $59{,}048$ calls.}
Restrict $f$ to the finite span of the start, minimizer and all gradients in the finite law. This preserves all trajectories. Set $L=1$. For an ordinary block of mass $M$ write $v=y_e-x_\star$. Substituting $p_e-f_\star\le\langle g_e,v\rangle$ in~\eqref{app:block} and completing a square gives
\[
 \|X-x_\star\|^2\ge C+(4M-2)(f_e-f_\star)+\|v-(M-1)g_e\|^2 .
\]
Taking expectations and applying Lemma~\ref{lem:huber} yields exact risk $1/(4M-2)$. The same conclusion holds if~\eqref{app:block} at the minimizer holds only in expectation with nonnegative mean credit.

Silver is an ordinary block by repeated equal-mass joins in Lemma~\ref{app:bin}. For GSW, the proof of Theorem~4.1 in \citet[p.~11]{gsw2026} at $u=x_\star$ gives~\eqref{app:block} in expectation with the credit omitted, $y_e=x_N^+$ and $M=\eta=(118/29)^k$ by their proof of Theorem~1.2. Retaining the final two terms gives the square above. Thus both Huber bounds are exact at all native horizons.

Zhang's unconditioned laws have nonnegative mean credit \citep[Theorem~3.3]{zhang2026}. With the fractions in that paper's Table~2, take $N(m)=\lceil m\rceil$ for $m<h$ and $N(m)=\max_q\sum_{i\in q}N(w_i m)$ otherwise. Comparing integer powers gives $N(M)=25{,}972$, $46{,}714$ and $27{,}695$ for four, five and eight blocks. Hence all draws fit, giving risk $1/(4M-2)$ in each case. For Divilkovskiy, the six observation bounds are $58{,}316$, $58{,}427$, $58{,}374$, $58{,}384$, $58{,}495$ and $58{,}442$ by integer enclosure. All fit. The unconditioned risk bound $1/(2W_0)$ in \citet[Appendix~E]{divil2026} and the Huber lower bound therefore coincide.
\section{Worst-case risk comparisons across horizons}\label{app:horizons}

Let $E=T+1$, and let $U=1+2\sum_t h_t$ for a schedule with a common step sum. Lemma~\ref{lem:huber} gives $\risk\ge1/(2U)$. We first compare with the four-thirds schedule, writing $U_C=U_0(E)\ge1.70E^{4/3}$ and $\risk(P_{0,T})=1/(2U_C)$. By Theorem~\ref{thm:rate}, any strict improvement of this schedule over a baseline extends to the selector. The reverse inequalities below occur before the first switch, where the selector uses the same schedule.

\begin{proposition}\label{prop:horizons}
For $T\ge15$, Algorithm~2 of \citet{divil2026} has strictly smaller worst-case expected error than Canopy exactly when
\[
 63\le T\le150,\qquad 152\le T\le154,\qquad\text{or}\qquad T=158.
\]
Canopy has strictly smaller worst-case expected error at every other such budget. Its risk is also strictly below that of Silver and GSW at their respective native horizons $T\ge15$ and the four-, five- and eight-block schedules of Zhang at every $T\ge15$.
\end{proposition}

\begin{proof}
\emph{Divilkovskiy, $T\le20{,}000$.}
Here Algorithm~2 uses the fixed schedule of \citet[Eq.~(D.2)]{divil2026}. Write $s_1=d_1=1$ and, for $n\ge2$, set $a=s_{\lfloor n/2\rfloor}$, $b=s_{\lceil n/2\rceil}$, $j=\max(1,\lfloor5n/16\rfloor)$,
\[
 s_n=\tfrac12(a+b+\sqrt{a^2+6ab+b^2}),\qquad
 d_n=P(s_{n-j},d_j),\qquad
 P(m,v)=2m+\tfrac12(v+\sqrt{v(v+8m)}).
\]
At a join let $w=P(m,v)$ and $t=\sqrt{v/w}$. Since $2m=w(1-t)$, the prefix and connector increase $U$ by $2m(1+t)=w-v$. Thus $U_D=d_E$ by induction. The terminal bound in Appendix D.1 of that paper and the Huber lower bound coincide, so the exact risk is $1/(2d_E)$.

Both recurrences are increasing in their inputs. Rounding each new $s_n,d_n$ down to a multiple of $10^{-12}$ gives a lower enclosure, and rounding up gives an upper enclosure. For $15\le T<198$, compare these with the exact rational $U_C=1+4\sum M(1-M/W)$ over the joins of Algorithm~\ref{alg:canopy}. The lower enclosure exceeds $U_C$ on the stated three ranges, and the upper enclosure is below $U_C$ elsewhere. For $198\le T\le20{,}000$, the upper enclosure $\bar d_E$ satisfies $(10\bar d_E)^3<17^3 E^4$ in every row. These finite inequalities use integer square roots and cross-multiplication. At $T=151,155$--$157$ and $159$--$197$, the lower enclosure of $d_E$ also exceeds $1.70E^{4/3}$. These 43 strict comparisons need the exact Canopy weight.

\emph{Divilkovskiy, $T>20{,}000$.}
Let $r=5/16$, $d=51/40$, $E_D=(T-6)/(1.006\cdot1.034)$ and $M_i=((1-r)r^i E_D)^d$. The first $N$ with $M_N<1$ satisfies $N\ge3$. Appendix D.2 of \citet{divil2026} gives $W_N=4$ and $W_i=P(M_i,W_{i+1})$. The same step-sum induction gives $U_D=W_0$ for every accepted draw. Write $g(x)=P(1,x)$, so $W_i/M_i=g(W_{i+1}/M_i)$. Since $M_{N-1}\ge1$ and $r^d<1/4$, three successive bounds on the ratios are
\[
 g(4)<8,\qquad g(2)<11/2,\qquad g(11/8)<9/2.
\]
The last bound persists because $g$ increases. Hence $U_D<(9/2)M_0<(45/16)T^d<1.70 E^{4/3}$, using $(11/16)^{51}<(5/8)^{40}$ and $(225/136)^{120}<20000^7$. Only a lower bound on Divilkovskiy's risk is needed in this regime.

\emph{Other schedules.}
For Silver \citep{silver} with $E=2^k$ and GSW \citep[Eq.~(1.1)]{gsw2026} with $E=3^k$, the step sum is $q^k-1$ for $q=1+\sqrt2$ and $q=118/29$, respectively. Indeed, at level $k+1$ Silver joins two level-$k$ lists with $1+q^{k-1}$, and GSW joins three with steps summing to $2+(q-3)q^k$. In both cases $2q^k<1.70 E^{4/3}$ at the first eligible levels $4$ and $3$, respectively, and the ratio decreases thereafter. For the three schedules of \citet[Theorems~4.1--4.2]{zhang2026} in Appendix~\ref{app:finite}, conditioning and padding preserve $U=2(E/c)^p-1<1.70 E^{4/3}$ since $c\ge2$ and $1<p<4/3$. The Huber lower bound gives the strict comparisons.
\end{proof}

\subsection{Optimized deterministic schedules}\label{app:obs}

OBS-F optimizes the split at every binary join \citep[Sections~4.1--4.2]{gsw2024}. In the notation of Proposition~\ref{prop:horizons}, replace the prescribed splits by maxima. With $\mathsf S_1=\mathsf F_1=1$, the two recursions over positive integers $a,b$ are
\[
 \mathsf S_n=\max_{a+b=n}J(\mathsf S_a,\mathsf S_b),\quad
 J(x,y)=\frac{x+y+\sqrt{(x+y)^2+4xy}}{2},\qquad
 \mathsf F_n=\max_{a+b=n}P(\mathsf S_a,\mathsf F_b).
\]
Here $\mathsf S_n$ is an ordinary mass and $\mathsf F_n$ a terminal weight. The step-sum identity in the preceding proof holds at any split. Thus the terminal bound and Lemma~\ref{lem:huber} give risk $1/(2\mathsf F_E)$.

\begin{proposition}\label{prop:obs}
For $T\ge15$, OBS-F has strictly smaller risk than Canopy at $15$--$154$, $156$--$158$, $161$--$162$ and $166$ calls. Canopy has strictly smaller risk at every other such horizon.
\end{proposition}
\begin{proof}
Write $s=\log_2(1+\sqrt2)$. By \citet[Theorem~4]{gsw2024}, $\mathsf S_n\le n^s$. We claim $\mathsf F_n\le W_n=(16/5)n^s$. This holds at $n=1$. For $a+b=n$ set $\lambda=a/n$. Since $5/4<s<159/125$, concavity gives
\[
 (1-\lambda)^{s/2}\le 1-5\lambda/8\le 1-5\lambda^s/8 .
\]
Hence $W_n-2\mathsf S_a\ge W_n(1-\lambda)^{s/2}\ge\sqrt{W_n\mathsf F_b}$ by induction. This is equivalent to $W_n\ge P(\mathsf S_a,\mathsf F_b)$ and proves the claim. For $E\ge59049$, the integer inequality $32^{375}<17^{375}59049^{23}$ now yields $\mathsf F_E<1.70 E^{4/3}\le U_0(E)$.

For $2\le n\le59049$ enclose each maximum by rounding down on lower inputs and up on upper inputs to multiples of $10^{-11}$. Both joins are increasing. For nonnegative $z$ and positive $x,y$ the exact comparisons are
\[
 \begin{aligned}
 z\ge J(x,y)&\iff z\ge x+y\ \text{ and }\ z(z-x-y)\ge xy,\\
 z\ge P(x,y)&\iff z\ge2x\ \text{ and }\ (z-2x)^2\ge zy .
 \end{aligned}
\]
For $n=E\ge16$ discard rows with upper endpoint below $1.70E^{4/3}$. In every remaining row the lower endpoint exceeds the selected $U_j(E)$ precisely on the listed ranges, and elsewhere the upper endpoint is smaller. The checks use integer products after clearing denominators.
\end{proof}

At $E=59049$ the scaled risk $10^7/(2\mathsf F_E)$ lies between $1.81267811094$ and $1.81267811096$. For the rate column, \citet[Theorem~5]{gsw2024} with $k=13$ gives
\[
 \max_{8192\le n<16384}\frac{1}{2\mathsf F_n}
 \left(\frac{n(1+2^{-13})}{59049}\right)^s.
\]
Using $295/232<s<2758/2169$ and the same enclosures gives a scaled upper bound of $1.81417$. The term at $n=8230$ exceeds $1.81416$ in these units.

\section{The two larger terminal trees}\label{app:trees}
The parent $\rho(i)$ determines the path to each node. The tables give the exact integers used by the sampler. For a leaf its visit probability $\pi_i$ is its sampling probability. All nonleaf probabilities are sums over descendant leaves. The accompanying certificates also supply the nonnegative multipliers and work ceilings.
\begin{center}
\small
\textbf{The $25$-node tree.} Mass, connector and visit columns are scaled by $10^6$.\par\smallskip
\begin{tabular*}{.95\linewidth}{@{\extracolsep{\fill}}rrrrr@{\hspace{26pt}}rrrrr@{}}
\toprule
$i$ & $\rho(i)$ & $\widehat w_i$ & $\hat a_i$ & $\widehat\pi_i$ & $i$ & $\rho(i)$ & $\widehat w_i$ & $\hat a_i$ & $\widehat\pi_i$\\
\midrule
0 & -- & 137036 & 0 & 1000000 & 13 & 0 & 1566 & 198 & 42238 \\
1 & 0 & 14868 & 6223 & 134484 & 14 & 13 & 698411 & 162789 & 42238 \\
2 & 1 & 655702 & 186171 & 134484 & 15 & 5 & 10985 & 2545 & 129338 \\
3 & 0 & 47805 & 18443 & 182090 & 16 & 15 & 509171 & 226246 & 129338 \\
4 & 3 & 584313 & 212403 & 182090 & 17 & 7 & 80155 & 35069 & 99738 \\
5 & 0 & 67837 & 46180 & 552333 & 18 & 17 & 254490 & 277463 & 75457 \\
6 & 5 & 548512 & 200435 & 13144 & 19 & 7 & 27124 & 10575 & 70098 \\
7 & 5 & 62677 & 39093 & 284511 & 20 & 19 & 337371 & 272107 & 70098 \\
8 & 7 & 408010 & 239167 & 44355 & 21 & 7 & 8741 & 2228 & 70320 \\
9 & 0 & 4889 & 1717 & 88855 & 22 & 21 & 377252 & 258956 & 70320 \\
10 & 9 & 685237 & 171121 & 88855 & 23 & 17 & 43541 & 9300 & 24281 \\
11 & 5 & 34158 & 12501 & 125340 & 24 & 23 & 167600 & 311512 & 24281 \\
12 & 11 & 457962 & 244326 & 125340 &  & & & &  \\
\bottomrule
\end{tabular*}
\end{center}\clearpage\begin{center}\small
\textbf{The $45$-node tree.} Mass and connector columns use scale $10^{10}$ and visit probabilities use $10^{31}$.\par\smallskip
\begin{tabular*}{.95\linewidth}{@{\extracolsep{\fill}}rrrrr@{}}
\toprule
$i$ & $\rho(i)$ & $10^{10}w_i$ & $10^{10}a_i$ & $10^{31}\pi_i$\\
\midrule
0 & -- & 1184958905 & 0 & 10000000000000000000000000000000 \\
1 & 0 & 94799177 & 37639261 & 1244710491730463340407941193722 \\
2 & 1 & 6931715949 & 1750886708 & 828096497319306639589228582722 \\
3 & 0 & 310427553 & 148664578 & 2066158168684231153024019070754 \\
4 & 3 & 6389195147 & 1966753817 & 914849004058570299068841436738 \\
\addlinespace[3.5pt]
5 & 0 & 656095977 & 462528061 & 5939214462113930002359060018641 \\
6 & 5 & 541962558 & 377710579 & 3228144884419595439172355269968 \\
7 & 0 & 31219029 & 8689099 & 598071422924072408457681609375 \\
8 & 7 & 7151007375 & 1624125592 & 598071422924072408457681609375 \\
9 & 5 & 192232160 & 83415447 & 1545292449946446916938973879123 \\
\addlinespace[3.5pt]
10 & 9 & 5102207402 & 2318562048 & 712719514262089142612867769604 \\
11 & 0 & 8405693 & 485042 & 151845454547303095751298107508 \\
12 & 11 & 7258419029 & 1547731331 & 151845454547303095751298107508 \\
13 & 5 & 95216863 & 26463614 & 663009645220952071217997286250 \\
14 & 13 & 5350113245 & 2224623335 & 663009645220952071217997286250 \\
\addlinespace[3.5pt]
15 & 6 & 665215800 & 383261517 & 1383827765714408037900483342470 \\
16 & 15 & 3013717545 & 2714549058 & 436855070969520740338143665475 \\
17 & 6 & 170423352 & 85808561 & 966056986549992847944769023417 \\
18 & 17 & 3887272238 & 2633239769 & 453721121315850118850758085876 \\
19 & 6 & 89170857 & 27699030 & 451079068372032629473124337792 \\
\addlinespace[3.5pt]
20 & 19 & 4085819772 & 2574054261 & 451079068372032629473124337792 \\
21 & 15 & 778506086 & 300760861 & 312918415071693454678489697421 \\
22 & 21 & 1625757981 & 3023241675 & 312918415071693454678489697421 \\
23 & 5 & 33799637 & 5216373 & 502767482526935575029733583300 \\
24 & 23 & 5546750470 & 2110650577 & 502767482526935575029733583300 \\
\addlinespace[3.5pt]
25 & 9 & 133590391 & 52666714 & 426137058056942320432969448271 \\
26 & 25 & 4643974279 & 2590538066 & 426137058056942320432969448271 \\
27 & 6 & 35798954 & 7200043 & 427181063783161923853978566289 \\
28 & 27 & 4246083377 & 2487661546 & 427181063783161923853978566289 \\
29 & 3 & 177389567 & 64380042 & 563893416659228360316882612480 \\
\addlinespace[3.5pt]
30 & 29 & 5790232848 & 2323946507 & 563893416659228360316882612480 \\
31 & 15 & 219782541 & 89006271 & 315228531250756928497578830496 \\
32 & 31 & 2443895814 & 2975581977 & 315228531250756928497578830496 \\
33 & 17 & 114496958 & 47932673 & 302407016011644063805124327608 \\
34 & 33 & 3506767519 & 2851314857 & 302407016011644063805124327608 \\
\addlinespace[3.5pt]
35 & 3 & 52763216 & 14482839 & 587415747966432493638295021536 \\
36 & 35 & 6143379774 & 2145323135 & 587415747966432493638295021536 \\
37 & 9 & 41755674 & 12147917 & 406435877627415453893136661248 \\
38 & 37 & 4907211056 & 2459654803 & 406435877627415453893136661248 \\
39 & 15 & 72142609 & 18238708 & 318825748422436914386271149078 \\
\addlinespace[3.5pt]
40 & 39 & 2760240307 & 2877644979 & 318825748422436914386271149078 \\
41 & 1 & 32145731 & 8273044 & 416613994411156700818712611000 \\
42 & 41 & 6757476155 & 1884707727 & 416613994411156700818712611000 \\
43 & 17 & 40094518 & 8452782 & 209928849222498665288886609933 \\
44 & 43 & 3711103011 & 2760861696 & 209928849222498665288886609933 \\
\bottomrule
\end{tabular*}
\end{center}
\clearpage
\section{Lower bounds from quadratic objectives}
\subsection{A uniform lower bound for randomized schedules}\label{app:chain}
For every fixed horizon $T$, a single quadratic gives a normalized gap of at least $1/[8(T+1)^2]$ for every draw of any schedule in~\eqref{eq:update}. For $u\in\mathbb R^{T+1}$ with fixed boundary value $u_0=1$, define
\[
 f(u)=\frac L8\sum_{i=1}^{T+1}(u_i-u_{i-1})^2.
\]
The linear part of the difference map has norm at most two by the triangle inequality, so $f$ is convex and $L$-smooth. From the zero initial point, the all-ones minimizer lies at squared distance $T+1$. The tridiagonal Hessian allows each gradient to extend the support by at most one coordinate. After $T$ steps the last coordinate is still zero on every draw, including for arbitrary dependence among steps. The same argument applies to methods whose iterates are linear combinations of the initial point and past gradients. By Cauchy--Schwarz the sum of squares is at least $(u_{T+1}-u_0)^2/(T+1)=1/(T+1)$. Multiplication by $L/8$ and normalization by $L(T+1)$ give the claim.

\subsection{Instability under an underestimated smoothness bound}\label{app:unstable}

Let $f(x)=x^2/2$, $x_0=1$, $L=1$, $\widehat L=1/2$ and $T=8{,}191$. For scalar steps the exact response is
\[
 |x_T|=\prod_{t=0}^{T-1}|1-2h_t|.
\]
Let $v_g$ be the product of each consecutive group of $16$ factors, with a final group of $15$. For $v_g>0$, the integer $a_g=\lfloor\log_2 v_g\rfloor$ is determined exactly by $2^{a_g}\le v_g<2^{a_g+1}$. Hence $|x_T|\ge 2^{\sum_g a_g}$. The minimum of $\sum_g a_g$ over the $16$ schedules in Table~\ref{tab:sensitivity} is $12{,}668$. An independent argument bounds the expectation under the full law.

\paragraph{A lower bound on the expectation.}
Consider the event that every expansion selects leaf $2$, whose path is $(0,1,2)$ on all three trees. In order of increasing tree size the leaf probabilities are
\[
 r_0=\frac{783}{5000},\qquad r_1=\frac{33621}{250000},\qquad
 r_2=\frac{414048248659653319794614291361}{5\cdot 10^{30}}.
\]
On this event Algorithm~\ref{alg:canopy} is deterministic. Each tree expansion at mass $M$ concatenates the three blocks of masses $w_0M,w_1M,w_2M$ with connectors $1+a_1M$ and $1+a_2M$. The binary splits and terminal joins are unchanged. The recursion yields $7{,}871$ positive steps and $320$ zeros, with $183$, $3$ and $4$ expansions of the $17$-, $25$- and $45$-node trees, respectively. Independence gives probability $r_0^{183}r_1^3r_2^4\ge2^{-513}$. The corresponding group exponents sum to $12{,}686$. Since the objective is nonnegative on the complementary event,
\[
 \EE f(x_T)\ge 2^{-513}\,2^{2\cdot12686-1}=2^{24858}.
\]
The ancillary data contain all $512$ integer exponents and the rational checks. The assumption $\widehat L\ge L$ required for Theorem~\ref{thm:rate} fails in this example.

\paragraph{Silver and FISTA.}
Starting from an empty schedule, form the Silver schedule by joining two copies of the preceding list with the step $1+(1+\sqrt2)^{j-1}$ at level $j=0,\ldots,12$. All steps satisfy $h_t\ge\sqrt2$, giving $|x_T|\ge(2\sqrt2-1)^T$. For FISTA let $s_0=1$ and $s_{t+1}=(1+\sqrt{1+4s_t^2})/2$. The update at $\widehat L=1/2$ gives $x_1=-1$ and
\[
 x_{t+1}=-x_t-\beta_t(x_t-x_{t-1}),\qquad \beta_t=(s_{t-1}-1)/s_t\quad(t\ge1).
\]
The signs alternate, so $|x_{t+1}|=(1+\beta_t)|x_t|+\beta_t|x_{t-1}|$. Since $1/2\le s_{t+1}-s_t\le1$, one has $\beta_t\ge1/2$ for $t\ge7$. The magnitudes therefore grow at least geometrically from then on.
\clearpage
\section{The exact work exponent of a fixed tree}\label{app:critical}

The inequality $C_p\le1$ gives a sufficient condition for the budget. For a fixed recursion it is also necessary. Consider a tree with $0<w_i<1$, at least two nodes on each path and positive probability on every leaf. Above a threshold $H$, apply this same tree independently at every expansion. Write $N(M)$ for the largest number of slots before padding. Below or at $H$, assume $1\le N(M)\le B$ on $[H\min_i w_i,H]$ for a finite $B$. In the four examples, $H$ is $3{,}250$, $12{,}800$, $23{,}800$ or $60{,}000$ and $H\min_i w_i\ge20$.

\begin{proposition}\label{prop:critical}
There is a unique $p_\star>0$ with $C_{p_\star}=1$. For this recursion $N(M)=\Theta(M^{1/p_\star})$. For $p>0$, $N(M)=O(M^{1/p})$ if and only if $p\le p_\star$.
\end{proposition}
\begin{proof}
The maximum of the finitely many strictly decreasing continuous functions $\sum_{i\in q}w_i^\alpha$ decreases continuously from the longest path length at $\alpha=0$ to zero. Write $\alpha_\star=1/p_\star$ for its unique crossing of one. With independent child draws and positive path probabilities, a maximizing path and the maximal child costs on it can occur together. Slot counts add, so for $M>H$,
\[
 N(M)=\max_q\sum_{i\in q}N(w_iM).
\]
Choose $c,C>0$ so that $cM^{\alpha_\star}\le N(M)\le CM^{\alpha_\star}$ on the base interval. Every descent reduces mass by a factor at most $\max_i w_i<1$. Substituting either bound in the recurrence propagates it unchanged, since $\max_q\sum_{i\in q}w_i^{\alpha_\star}=1$. Induction on the finite recursion depth proves the claim.
\end{proof}

\begin{center}
\begin{tabular}{@{}rccr@{}}
\toprule
Nodes & Lower endpoint & Upper endpoint & Limiting leaf\\
\midrule
17 & 1.3333583300968 & 1.3333583300969 & 12\\
25 & 1.3400468351864 & 1.3400468351865 & 2\\
45 & 1.3500502373982 & 1.3500502373983 & 30\\
85 & 1.3555401917265 & 1.3555401917266 & 70\\
\bottomrule
\end{tabular}
\end{center}
Each interval strictly encloses $p_\star$. At the lower endpoint every path costs less than one. At the upper endpoint only the listed path exceeds one and all others cost strictly less than one. These integer checks are independent of Lean. Enclose $1/p$ by adjacent multiples of $2^{-56}$, using the larger exponent for a lower bound. For each binary digit, form successive square roots of $w_i$ and multiply the factors indicated by the digit. Round every root and product outwards to a multiple of $10^{-24}$, using integer square roots. Summing the bounds along paths gives the comparisons.

The active paths at the thresholds are $(0,3,29,30)$ and $(0,5,13,69,70)$ in the two larger trees. They differ from the shallow path active at $1.35$ and $1.3555$. For a prefix of mass $\Theta(T^p)$, any $p>p_\star$ requires superlinear work on some draws. This obstruction concerns the fixed weights and recursion. Changing either can change the threshold.

\section{Separating step length, dependence and tree size}\label{app:mechanism}
\paragraph{Dependence across steps.}
Take $T=74$, $f(x)=x^2/2$ and $x_0=L=1$. The eight possible schedules have identical step sums $S_T\simeq271.365$. They allow exact enumeration of the mean gap. Replacing each step by its mean preserves this sum. Resampling each time index independently from its marginal preserves the sum in expectation. The three gaps, including zero padding, are
\[
\begin{array}{llr}
 \text{Joint schedule} & \tfrac12\EE\prod_t(1-h_t)^2 & 4.51718\times10^{-7}\\
 \text{Coordinate means} & \tfrac12\prod_t(1-\EE h_t)^2 & 7.55749\times10^{20}\\
 \text{Independent marginals} & \tfrac12\prod_t\EE(1-h_t)^2 & 3.48693\times10^{43}.
\end{array}
\]
The entries follow from $x_T=\prod_t(1-h_t)$ using rational arithmetic and rounding only the final values. On this objective, the dependence across steps keeps the expected product small. Neither the common sum nor knowledge of each step's marginal distribution is sufficient to establish the upper bound.

\clearpage
\paragraph{Changing the tree at fixed terminal weights.}
Keep the complete list of terminal prefix masses and connectors of law $2$, but use the $17$-node ordinary recursion at every scale. For a prefix of mass $m$ define
\[
 D(m)=
 \begin{cases}
 \min\{n:A_n\ge m\},& m\le3250,\\
 \max_q\sum_{i\in q}D(w_im),&m>3250,
 \end{cases}
\]
using the $17$-node fractions. Lemma~\ref{app:mass} and slot additivity give an upper bound on the number of unpadded calls by summing $D(m)$ over the terminal prefixes. Each prefix is followed by one connector, which accounts for the endpoint slot. To exhibit a realizable count, use the first maximizing leaf in index order at every tree expansion, including expansions in the capacity table, and execute the binary splits as specified. Each chosen leaf has positive probability.

At $6{,}560$ calls the upper bound and the realized count both equal $6{,}500$. Since the substituted blocks are ordinary with unchanged masses, Lemmas~\ref{lem:weight} and~\ref{lem:huber} give exactly the same worst-case risk as law $2$. At $19{,}682$ calls the bound is $19{,}779$ and the exhibited draw needs $19{,}767$ calls. Hence this substitution violates the budget on some draws even though it preserves the step sum.

\paragraph{Training gaps at fixed terminal weights.}
The table summarizes the restricted schedule at $6{,}560$ calls in the units of Table~\ref{tab:tasks}. Ratios divide the mean gap of the full law by that of the restricted law. The last column counts subsets on which the full law has the smaller mean gap.
\begin{center}
\begin{tabular}{@{}lrrrrcr@{}}
\toprule
Dataset & Mean & P90 & Max & Ratio & $95\%$ interval & Subsets\\
\midrule
Digits & 0.6092 & 0.6120 & 0.6129 & 0.99065 & $[0.97659,0.99643]$ & $11/12$\\
WDBC & 7.182 & 7.189 & 7.192 & 0.99765 & $[0.99660,0.99840]$ & $12/12$\\
\bottomrule
\end{tabular}
\end{center}
Each method uses $16$ independently sampled schedules. Within each subset, P90 is the midpoint of the $14$th and $15$th ordered gaps. Each bootstrap replicate draws $12$ subset indices with replacement and one vector of $16$ schedule indices with replacement per randomized law. A vector is shared across the resampled subsets to preserve the experimental pairing. We use the $0.025$ and $0.975$ quantiles of the $10{,}000$ resulting ratios of means.

\paragraph{Influence of individual subsets.}
At $19{,}682$ calls, omitting one subset at a time gives gap ratios to OBS-F in $[0.386,0.415]$ on Digits and $[0.707,0.739]$ on WDBC, rounded to three decimals. For Divilkovskiy's Algorithm~2 the corresponding ranges are $[0.387,0.417]$ and $[0.707,0.739]$. Thus the ordering persists under any single deletion. The magnitude of the reduction on a new dataset cannot be inferred from these intervals.

\end{document}